\documentclass[10pt,twocolumn,letterpaper]{article}

  \usepackage[pagenumbers]{cvpr}
  \usepackage{placeins}
  \ifdefined\pdfminorversion\pdfminorversion=7\fi

\usepackage[T1]{fontenc}
\usepackage{multirow}
\usepackage{tikz}
\usepackage{pgfplots}
\pgfplotsset{compat=1.18}
\usepgfplotslibrary{groupplots}
\definecolor{btctrl}{HTML}{A2A2A8} %
\definecolor{btours}{HTML}{5547C2}
\pgfdeclareplotmark{btstar}{%
  \pgfpathmoveto{\pgfqpoint{0.000\pgfplotmarksize}{1.000\pgfplotmarksize}}%
  \pgfpathlineto{\pgfqpoint{-0.247\pgfplotmarksize}{0.340\pgfplotmarksize}}%
  \pgfpathlineto{\pgfqpoint{-0.951\pgfplotmarksize}{0.309\pgfplotmarksize}}%
  \pgfpathlineto{\pgfqpoint{-0.399\pgfplotmarksize}{-0.130\pgfplotmarksize}}%
  \pgfpathlineto{\pgfqpoint{-0.588\pgfplotmarksize}{-0.809\pgfplotmarksize}}%
  \pgfpathlineto{\pgfqpoint{-0.000\pgfplotmarksize}{-0.420\pgfplotmarksize}}%
  \pgfpathlineto{\pgfqpoint{0.588\pgfplotmarksize}{-0.809\pgfplotmarksize}}%
  \pgfpathlineto{\pgfqpoint{0.399\pgfplotmarksize}{-0.130\pgfplotmarksize}}%
  \pgfpathlineto{\pgfqpoint{0.951\pgfplotmarksize}{0.309\pgfplotmarksize}}%
  \pgfpathlineto{\pgfqpoint{0.247\pgfplotmarksize}{0.340\pgfplotmarksize}}%
  \pgfpathclose\pgfusepathqfillstroke}
\DeclareRobustCommand{\markwam}{\tikz[baseline=-0.55ex]{\draw[btctrl, line width=0.8pt] (0,0) -- (0.42,0); \draw[btctrl] plot[mark=triangle*, mark size=2.2pt, mark options={fill=btctrl, draw=white, line width=0.3pt}] coordinates {(0.21,0)};}}
\DeclareRobustCommand{\markours}{\tikz[baseline=-0.55ex]{\draw[btours, line width=0.9pt] (0,0) -- (0.42,0); \draw[btours] plot[mark=btstar, mark size=2.8pt, mark options={fill=btours, draw=white, line width=0.3pt}] coordinates {(0.21,0)};}}
\usepackage{pifont}
\usepackage{colortbl} %
\usepackage{algorithm}    %
\usepackage{algpseudocode}
\definecolor{perfseg}{HTML}{5547C2} %
\definecolor{perffinetuned}{HTML}{ECECF4}
\definecolor{perfgeneralist}{HTML}{E6F2EA}
\definecolor{perfbest}{HTML}{C7B6EE}
\definecolor{perfsecond}{HTML}{E8E0F8}
\definecolor{rarepurple}{HTML}{5547C2}
\colorlet{rarerow}{perfbest!45}
\newcommand{\perfbestcell}[1]{\textbf{#1}}
\newcommand{\perfsecondcell}[1]{\textit{#1}}
\definecolor{perftrained}{HTML}{DCE9F7}

\newcommand{\mypara}[1]{\par\noindent\textbf{#1}}

\definecolor{methodred}{RGB}{190,0,0}

\AtBeginDocument{\pdfstringdefDisableCommands{}}

\newcommand{\ourmethod}{RARE\xspace}
\newcommand{\ourlabel}{RARE (ours)\xspace}
\newcommand{\ourcell}{\shortstack{RARE\\(ours)}}
\newcommand{\venuetag}[1]{{\color{black!45}\tiny\,#1}} %
\definecolor{gaingreen}{HTML}{3F7D33} %
\DeclareRobustCommand{\gaincell}[1]{{\boldmath\textcolor{rarepurple}{$#1$}}} %

\newcommand{\suppmat}{\textit{Supp.~Mat.}}

\definecolor{cvprblue}{rgb}{0.21,0.49,0.74}

  \usepackage[breaklinks,colorlinks,allcolors=cvprblue]{hyperref}
  \hypersetup{
    pdftitle={Action-aware visual steering for world-action models},
    pdfauthor={Guofeng Mei, Zanxi Ruan, Qinfeng Xiao, Jaime Corsetti,
      Chenhan Jiang, Marco Cristani, Yiming Wang, Fabio Poiesi}
  }

\def\confName{CVPR}
\def\confYear{2027}

\title{Action-aware visual steering for world-action models}

  \author{%
  Guofeng Mei\textsuperscript{1}\qquad
  Zanxi Ruan\textsuperscript{2}\qquad
  Qinfeng Xiao\textsuperscript{3}\qquad
  Jaime Corsetti\textsuperscript{1}\\[3pt]
  Chenhan Jiang\textsuperscript{4}\qquad
  Marco Cristani\textsuperscript{2,5}\qquad
  Yiming Wang\textsuperscript{1}\qquad
  Fabio Poiesi\textsuperscript{1}\\[0pt]
  {\normalsize\textsuperscript{1}Fondazione Bruno Kessler\qquad
   \textsuperscript{2}University of Verona\qquad
   \textsuperscript{3}Hong Kong Polytechnic University}\\[0pt]
  {\normalsize\textsuperscript{4}Hong Kong University of Science and Technology\qquad
   \textsuperscript{5}Reykjav\'{i}k University}\\[0pt]
  {\small Email: \href{mailto:gmei@fbk.eu}{\texttt{gmei@fbk.eu}}\qquad
   Project page: \url{https://tev-fbk.github.io/rare/}}\\[4pt]
  \raisebox{-0.5\height}{\includegraphics[width=70pt]{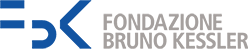}}\hspace{16pt}%
\raisebox{-0.5\height}{\includegraphics[width=82pt]{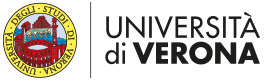}}\hspace{16pt}%
\raisebox{-0.5\height}{\includegraphics[width=86pt]{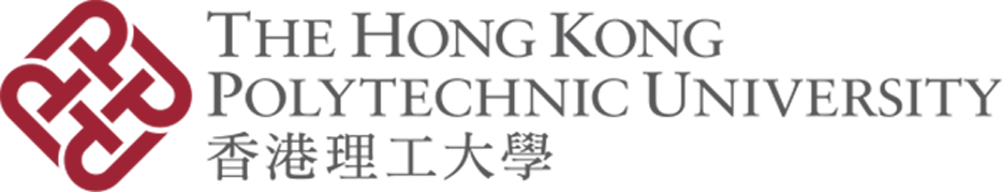}}\hspace{16pt}%
\raisebox{-0.5\height}{\includegraphics[width=84pt]{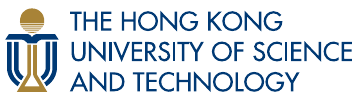}}\hspace{16pt}%
\raisebox{-0.5\height}{\includegraphics[width=100pt]{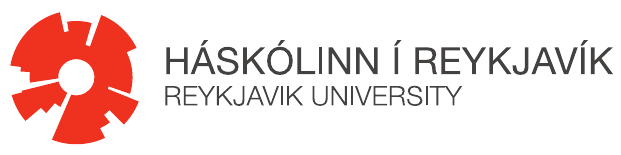}}%
}

  \makeatletter
  \patchcmd{\@maketitle}{\vskip .375in}{\vskip .125in}{}{\PackageError{arxiv}{Title spacing patch failed}{Check cvpr.sty.}}
  \patchcmd{\@maketitle}{\vspace*{24pt}}{\vspace*{16pt}}{}{\PackageError{arxiv}{Author spacing patch failed}{Check cvpr.sty.}}
  \patchcmd{\@maketitle}{\vspace*{12pt}}{\vspace*{0pt}}{}{\PackageError{arxiv}{Logo spacing patch failed}{Check cvpr.sty.}}
  \makeatother

\begin{document}
\twocolumn[{%
\vspace{-2mm}
\renewcommand\twocolumn[1][]{#1}%
\maketitle
\begin{center}
\centering
\captionsetup{type=figure}
\includegraphics[width=\textwidth]{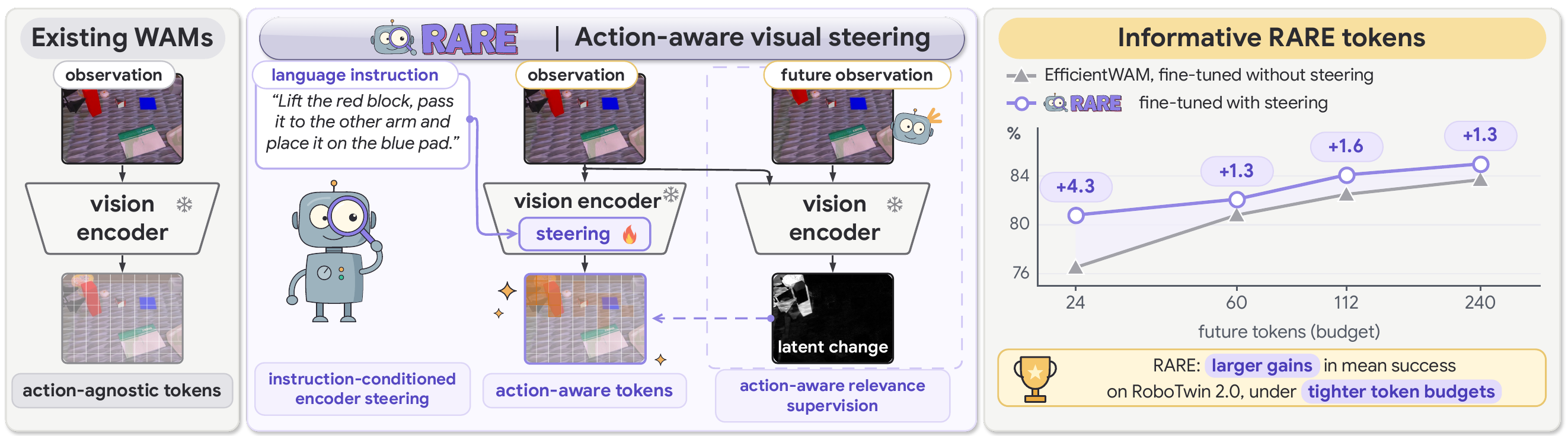}
\vspace{-19pt}
\caption{Action-aware visual steering.
Existing efficient WAMs use frozen, instruction-agnostic encoders, spending their budget on \textit{action-agnostic} tokens (left).
\ourmethod lets instructions steer intermediate features via trainable modules, yielding \textit{action-aware} tokens without changing token counts (center).
Without relevance labels, spatial allocation is supervised by latent changes between current and future demonstration frames.
Under matched token counts, \ourmethod{} improves mean success at every future-token budget (right).
}
\label{fig:teaser}
\end{center}
}]
\begin{abstract}
World-action models (WAMs) couple future visual prediction with robot control, but often encode the current observation with a frozen, instruction-independent visual encoder.
Action instruction conditioning interprets the resulting tokens but does not adapt the encoder's intermediate representations to the action.
We introduce \ourmethod, an action-aware visual steering method that adapts these features through bounded rotations driven by instruction and region context, preserving the WAM's token count and prediction schedule.
An attention module allocates feature updates and predicts relevance, supervised by two demonstration-derived targets.
The observed-change target measures differences between frozen encodings of a demonstration clip.
The action-sensitivity target measures the current policy's action-loss sensitivity to each visual token.
Deployment needs only current images and the instruction, with no future frames or backward pass.
Across all 50 RoboTwin~2.0 tasks, \ourmethod outperforms matched unsteered fine-tuning baselines at every future-token budget, gaining 4.3 points at 24 tokens to match the 60-token baseline.
\end{abstract}    
\section{Introduction}
\label{sec:intro}
World-action models (WAMs) use predicted future observations to guide action generation~\cite{cheang2024gr2,hu2025vpp,li2025uva}.
Many WAMs encode current observations with a frozen pretrained visual encoder and pass the resulting latents, with the action language instruction, to a downstream predictor~\cite{li2025uva,li2026efficientwam} (\cref{fig:teaser}, left).
Freezing the encoder preserves the latent space in which the predictor forecasts future frames and avoids backpropagation through the encoder.
Predictor cost grows with the number of visual tokens, so efficient WAMs keep the token budget small by predicting in low-resolution latents~\cite{li2026efficientwam,chun2026sparse}.
Each token then summarizes a large image region, and the encoder's pretraining objectives determine what it retains.
The resulting tokens are therefore \textit{action-agnostic}, \ie, they need not retain the spatial and semantic information relevant to the prompted action~\cite{karamcheti2023voltron}.
This motivates our central question.
\textit{Under a fixed token budget, how can the instructed action explicitly inform visual encoding?}

Addressing this question is challenging.
First, how can action awareness enter a pretrained vision encoder without disrupting its feature space?
The adaptation must control local feature perturbations while preserving the spatial grid and token count expected by the WAM.
Second, what supervision can teach the encoder where to adapt?
An instruction names objects, actions and goals, but no label indicates which regions matter for the requested action.

To address these challenges, we introduce \textbf{R}elevance-supervised \textbf{A}ction-aware \textbf{R}otation of \textbf{E}ncoder features (\ourmethod), an action-aware visual steering method that adapts the features of a frozen encoder through two coupled components, one for each challenge.
\emph{Instruction-conditioned encoder steering} addresses the first challenge: the instruction adjusts intermediate encoder features at both training and inference, while bounding the local perturbation of each feature.
\emph{Action-aware relevance supervision} addresses the second: during training, it tells the steering where to act, using spatial targets from robot demonstrations instead of manual relevance labels, which are rarely available.

The encoder steering is inspired by action instruction-conditioned feature modulation and encoder adaptation~\cite{perez2018film,brohan2023rt1,ruthardt2026steervit}.
We introduce small steering modules inside the vision encoder that read the instruction and a superpixel summary of the current scene. 
We then apply bounded feature rotations on intermediate features to preserve local feature norms, the spatial grid and the number of WAM tokens.
The relevance supervision teaches the modules which image regions should receive stronger steering. 
Because demonstrations do not label which parts of an image matter for an action, we derive two complementary cues from them. The \emph{observed-change} target highlights regions that change most as the demonstration unfolds, often including the gripper and the object being moved~\cite{pathak2017learning}. The \emph{action-sensitivity} target highlights regions whose visual features most affect the policy's error in predicting the demonstrated action~\cite{ancona2018towards,xu2026sparseplanning}. The first suggests where the action takes place, and the second which visual information shapes the policy's prediction. Neither is a direct label of relevance, but together they guide steering toward potentially useful regions. We hypothesize that focusing steering on these regions makes the frozen encoder's features more useful for action generation.

Because both targets rely on recorded future frames or demonstrated actions, they are restricted to training.
At inference, \ourmethod operates solely on the current images and instruction without future observations, steering the encoder only once per action chunk.
Executed outside the denoising loop, this step adds no cost per denoising step and preserves the base model's denoising schedule.

To measure the benefit of steering at a fixed inference budget, we compare \ourmethod with matched baselines~\cite{li2026efficientwam}.
We evaluate on all 50 RoboTwin~2.0 tasks~\cite{chen2025robotwin2}, across clean and randomized scenes.
At both 60 and 240 future tokens, \ourmethod improves mean success rate over matched fine-tuning baselines by $\approx$1.3 percentage points, achieving 82.0\% and 85.0\%, respectively.
At 60 future tokens, steering introduces minimal inference overhead, adding only 0.4\% more FLOPs and $\approx$10\% more latency per policy step without altering token counts or prediction schedules.

\noindent In summary, our main contributions are:
\begin{itemize}
    \interlinepenalty=10000
    \item We introduce \ourmethod for \emph{action-aware visual steering}, which makes each visual token more informative for the instructed action, improving performance under a limited token budget without adding WAM tokens.
    \item We design \emph{bounded feature rotations} that preserve local feature norms and bound the angle of each update.
    \item We introduce \emph{action-aware relevance supervision} that learns where to steer from demonstrations, using observed-change and action-sensitivity targets.
    \item We empirically find that steering becomes increasingly important under tight token budgets, yielding a 4.3-point improvement with just 24 tokens.
\end{itemize}

\section{Related work}\label{sec:related}

\noindent\textbf{World-action models and efficiency.}
World models predict observations or latent states for planning and policy learning~\cite{finn2017foresight,ha2018world,hafner2019planet,hafner2020dreamer,hafner2025dreamerv3}.
DINO-WM \cite{zhou2025dinowm} plans on predictions in a frozen visual feature space.
WAMs tie visual prediction more directly to action generation.
UniPi \cite{du2023unipi} recovers actions from a generated video plan, GR-2 \cite{cheang2024gr2} and UVA \cite{li2025uva} learn joint visual and action prediction, and Video Prediction Policy \cite{hu2025vpp} conditions a policy on predictive video representations.
To cut the cost of future prediction, EfficientWAM \cite{li2026efficientwam} combines a compact model with coarse future representations and fewer video denoising steps.
Fast-WAM \cite{yuan2026fastwam} keeps video prediction for training but drops future generation at deployment, and GlanceWAM \cite{wang2026glancewam} decouples the rate of future imagination from that of control.
Faster-WAM \cite{zhao2026fasterwam}, RIFT \cite{zhang2026rift} and Rolling-WAM \cite{zhou2026rollingwamworldactionmodels} study the efficient use of future information at inference.
\ourmethod complements them with action-aware steering of current-observation features, leaving token layouts and prediction schedules unchanged.

\noindent\textbf{Instruction-conditioned visual representations.}
The usefulness of pretrained visual features depends on the downstream control task~\cite{hansen2023pretraining,majumdar2023vc1}.
FiLM \cite{perez2018film} modulates visual features with text-conditioned affine transformations, RT-1 \cite{brohan2023rt1} conditions image features on the instruction for control, and Voltron \cite{karamcheti2023voltron} learns representations from captioned human videos.
Without instruction conditioning, AdaptFormer \cite{chen2022adaptformer} adapts a frozen visual transformer through lightweight added modules.
SteerViT \cite{ruthardt2026steervit} inserts language cross-attention into a frozen visual encoder and trains it with referring-region segmentation supervision.
\ourmethod differs from these established ideas by coupling instruction and region context, applying locally bounded feature rotations, and supervising the attention that allocates them inside a WAM with observed-change and action-sensitivity targets.
These targets follow motion-based feature learning \cite{pathak2017learning} and gradient-based attribution \cite{ancona2018towards}, and provide spatial supervision without assigning causal relevance to objects.
AGRA \cite{qiu2026agra} also addresses the mismatch between visual prediction and control, by aligning intermediate video features with a visual foundation encoder.
\ourmethod instead acts on the current-observation encoder and is supervised by demonstrated interactions, without a semantic teacher.
\begin{figure*}[t]
\centering
\includegraphics[width=\textwidth]{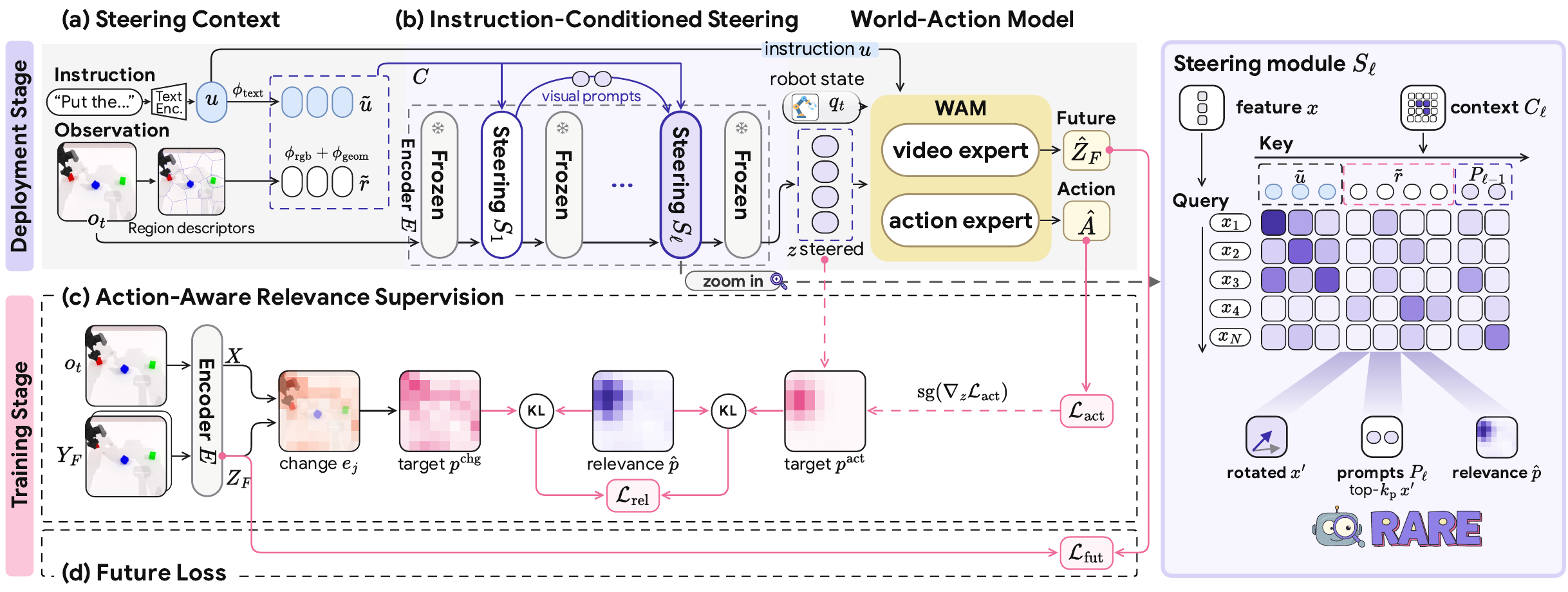}
\vspace{-7mm}
\caption{\ourmethod's architecture.
(a) Instruction embeddings and superpixel descriptors condition frozen-encoder steering.
(b) Steering modules apply norm-preserving bounded rotations and propagate visual prompts, while shared attention allocates updates and predicts relevance $\hat{p}$.
(c) Observed-change and action-sensitivity targets supervise $\hat{p}$ via $\mathcal{L}_{\mathrm{rel}}$, optimized jointly with the action loss $\mathcal{L}_{\mathrm{act}}$ and (d) the future loss $\mathcal{L}_{\mathrm{fut}}$.
At deployment, steering uses only current observations and instructions, preserving token counts and denoising schedules.
}
\label{fig:overview}
\end{figure*}

\noindent\textbf{Spatial relevance and visual computation.}
Token merging \cite{bolya2023tome}, pruning \cite{rao2021dynamicvit} and caching \cite{liu2025teacache} reduce computation by removing or reusing redundant visual information.
FastV \cite{chen2024fastv}, SparseVLM \cite{zhang2025sparsevlm}, EfficientVLA \cite{yang2025efficientvla} and VLA-Cache \cite{xu2025vlacache} make these selections task-dependent, and Sparse Imagination \cite{chun2026sparse} studies reduced spatial coverage in visual world-model planning.
\ourmethod instead keeps every current visual token and changes only its features, with superpixels \cite{achanta2012slic,jampani2018ssn} supplying spatial context within the fixed grid.
Its predicted relevance only allocates steering. It neither weights the future loss nor explains policy decisions, separating the effect of instruction-conditioned representations from changes in token coverage or loss weighting.

\section{\ourmethod}
\label{sec:method}

\ourmethod performs action-aware visual steering by adapting the features of the frozen encoder that embeds a WAM's observations into tokens (\cref{fig:overview}).
\emph{Instruction-conditioned encoder steering} applies bounded rotations to intermediate encoder features, without changing the token count.
\emph{Action-aware relevance supervision} teaches the steering where to act, using spatial targets derived from robot demonstrations during training.
The steering attention both allocates feature updates and provides the supervised relevance prediction.

\mypara{Base WAM.}
At robot step $t$, the policy receives multi-camera images $o_t$, instruction-token embeddings $u$, and robot state $q_t$.
Across views $v\in\mathcal V$, let $\mathcal N_v$ denote the valid current-token indices for view $v$, with $\mathcal N=\bigcup_{v\in\mathcal V}\mathcal N_v$.
The frozen encoder $E$ outputs $z^0=\operatorname{pack}(E(o_t))$, where $\operatorname{pack}(\cdot)$ concatenates latent cells per fixed spatial patch into a token $z_i^0\in\mathbb R^{D_z}$ ($i\in\mathcal N$).
Conditioned on $(z^0,u,q_t)$, the WAM's action and video experts jointly learn action generation and future visual prediction via flow-matching~\cite{lipman2023flow} objectives $\mathcal L_{\mathrm{act}}$ and $\mathcal L_{\mathrm{fut}}$.
Given recorded future images $Y_F$ with frozen, unsteered latent targets $Z_F$ and normalized demonstration action chunks $A$, both losses compute the batch-averaged MSE between predicted and target flow velocities constructed from $A$ and $Z_F$, respectively, with Gaussian noise under the flow-matching timestep schedule.

\subsection{Instruction-conditioned encoder steering}
\label{sec:steering}

We replace $z^0$ with $z=\operatorname{pack}(E_\theta(o_t;C))$, where $\theta$ contains the trainable parameters of the added steering modules, context connectors and relevance readout, and $C$ is their base context.
The original encoder weights remain frozen, and future targets continue to use unsteered $E$.
At each steering module, cross-attention constructs a context-dependent update direction and an attention-derived spatial allocation. 
A gated update changes each feature's direction while preserving its norm.
The same attention also yields a relevance prediction, which is supervised during training.
Task losses also reach the steered features through later encoder layers, whose weights are frozen but whose operations remain differentiable with respect to their inputs.

\mypara{Instruction and region context.}
The instruction alone cannot describe where objects are in the current scene.
The context therefore combines the instruction with region descriptors, which also serve as units for allocating steering.
Camera-local superpixels \cite{achanta2012slic} partition each view into non-empty regions indexed by $R_v$, with unique indices across cameras and union $R=\bigcup_{v\in\mathcal V}R_v$.
For each region $r$, we pool an early-encoder appearance descriptor $f_r$ and collect its centroid, extent, area and camera identity in $\zeta_r$.
Learned context connectors $\phi_{\mathrm{text}}$, $\phi_{\mathrm{rgb}}$ and $\phi_{\mathrm{geom}}$ map instruction, appearance and geometry inputs to the common width $D_C$.
We add learned type embeddings to $\phi_{\mathrm{text}}(u)$ and $\phi_{\mathrm{rgb}}(f_r)+\phi_{\mathrm{geom}}(\zeta_r)$, and denote the resulting instruction sequence and region token by $\tilde u$ and $\tilde r_r$, respectively.
Their concatenation is $C=[\tilde u;\tilde r_1;\dots;\tilde r_{|R|}]$, where $[\,;\,]$ concatenates tokens along the sequence dimension.

\mypara{Bounded feature rotation.}
To limit perturbations of the pretrained encoder, we preserve each incoming feature's magnitude and learn only a bounded change in its direction.
This still lets the instruction alter relative channel responses.
We insert $L$ steering modules $S_\ell$, indexed by $\ell=1,\dots,L$, between frozen encoder blocks.
At module $\ell$, $x=x_{\ell a}\in\mathbb R^{D_\ell}$ is the incoming feature at encoder position $a$, and $D_\ell$ is its channel dimension.
Cross-attention~\cite{vaswani2017attention} to the module's context $C_\ell$ produces $U_{\ell a}\in\mathbb R^{D_\ell}$, where $C_1=C$ and later contexts also contain the visual prompts defined below.
For nonzero $x$, projecting out the parallel component gives the tangent direction $d_{\ell a}=U_{\ell a}-(x^\top U_{\ell a}/\|x\|_2^2)x$.
If it is nonzero, we apply a gated update and restore the norm:
\begin{equation}
 h_{\ell a}=x+\psi_\ell w_{\ell a}\|x\|_2\frac{d_{\ell a}}{\|d_{\ell a}\|_2},
 x'_{\ell a}=\|x\|_2\frac{h_{\ell a}}{\|h_{\ell a}\|_2}.
 \label{eq:module}
\end{equation}
Here $h_{\ell a}$ is the proposed feature and $x'_{\ell a}$ its norm-restored output. Zero inputs or zero tangent directions receive no update.
The scalar gate $\psi_\ell=\kappa\tanh(\gamma_\ell/\kappa)$ has learned parameter $\gamma_\ell$ and bound $\kappa>0$.
The steering weight $w_{\ell a}$ scales the tangent step, with minimum and maximum values $0<w_{\min}\leq1\leq w_{\max}$.
Because the update is orthogonal to $x$, the rotation angle $\arctan(|\psi_\ell|w_{\ell a})$ is at most $\arctan(\kappa w_{\max})$.
Setting $\gamma_\ell=0$ initializes each module to the identity, as with zero-initialized cross-attention gates in Flamingo~\cite{alayrac2022flamingo} and SteerViT~\cite{ruthardt2026steervit}.
Rotated in place, each feature changes its content but keeps its grid position.

\mypara{Allocating steering across regions.}
The steering weight $w_{\ell a}$ determines where the bounded feature rotations are concentrated.
We use instruction attention as the allocation signal trained by the relevance supervision below.
Specifically, $w_{\ell a}$ is derived from $m_{\ell a}\in[0,1]$, the head-averaged attention mass on instruction tokens in the joint softmax over $C_\ell$.
We normalize this mass over the valid positions $\mathcal I_\ell$ as $\alpha_{\ell a}=m_{\ell a}/\sum_{a'\in\mathcal I_\ell}m_{\ell a'}$.
For $a\in\mathcal I_\ell$, the overlap $\pi_{\ell ar}$ is the fraction of its valid area covered by region $r$, with $\sum_{r\in R}\pi_{\ell ar}=1$.
It defines the region area $n_{\ell r}=\sum_{a\in\mathcal I_\ell}\pi_{\ell ar}$ and the camera area $N_{\ell v}=\sum_{r\in R_v}n_{\ell r}$ on this grid.
Overlaps and areas are fixed with respect to learning, and only positive-area regions enter the allocation.

We aggregate instruction attention within superpixels to assign spatially coherent steering weights across each local region.
For $r\in R_v$, we pool attention as $\mathrm{TF}_{\ell r}=\sum_{a\in\mathcal I_\ell}\pi_{\ell ar}\alpha_{\ell a}$ and use the inverse-area factor $\mathrm{IDF}_{\ell r}=\min\{c_{\mathrm{IDF}},\log(1+N_{\ell v}/n_{\ell r})\}$.
The pooled mass depends on both regional attention and region area.
As in TF--IDF weighting~\cite{sivic2003video}, the factor down-weights regions that occupy a large share of the view, and the cap $c_{\mathrm{IDF}}>0$ prevents over-amplifying very small regions.
For $r\in R_v$, the positive region score is $\omega_{\ell r}=(\mathrm{TF}_{\ell r}+\epsilon n_{\ell r}/N_{\ell v})\mathrm{IDF}_{\ell r}$, where $\epsilon>0$ prevents zero scores.
We convert these scores to relative region densities $\delta_{\ell r}$ and then to steering weights:
\begin{equation}
\begin{aligned}
\delta_{\ell r}&=\frac{N_{\ell v}\omega_{\ell r}}{n_{\ell r}\sum_{r'\in R_v}\omega_{\ell r'}},\\
 w_{\ell a}&=\operatorname{clip}\left(1-\beta+\beta\sum_{r\in R}\pi_{\ell ar}\delta_{\ell r},\,w_{\min},w_{\max}\right).
\end{aligned}
\label{eq:allocation_main}
\end{equation}
Region scores proportional to area, $\omega_{\ell r}\propto n_{\ell r}$ within each camera, give $\delta_{\ell r}=1$.
In \cref{eq:allocation_main}, $\beta\in[0,1]$ blends the relative density with the uniform steering weight of one.
The operator $\operatorname{clip}$ clamps its first argument to $[w_{\min},w_{\max}]$.

\mypara{Visual prompts.}
To let later modules build on what earlier modules found relevant, we pass the most instruction-attended features forward as visual prompts.
After each module $\ell<L$, we select up to $k_{\mathrm p}$ valid positions with the largest mass $m_{\ell a}$, where $k_{\mathrm p}$ is the maximum prompt count, and project their updated features $x'_{\ell a}$ to width $D_C$.
These vectors form the visual prompts $P_\ell$, and the next module uses $C_{\ell+1}=[C;P_\ell]$.
The prompts serve only as cross-attention context inside the encoder.

\mypara{Relevance prediction.}
To supervise spatial allocation, we derive a relevance distribution from the instruction attention that allocates steering.
Let $\mathcal M\subseteq\{1, \dots, L\}$ contain the modules at the final latent resolution.
Their mean mass at current latent cell $c$ is $\bar m_c=|\mathcal M|^{-1}\sum_{\ell\in\mathcal M}m_{\ell c}$, with $m_{\ell c}$ denoting the same attention mass indexed on this shared grid.
For the valid cells $\mathcal G_i$ of token $i$, the log-score is $\xi_i=\log\sum_{c\in\mathcal G_i}\bar m_c^\nu$, where the learned exponent $\nu>0$ controls the sharpness of the prediction.
A camera-wise softmax yields $\hat p_{vi}=\exp(\xi_i)/\sum_{i'\in\mathcal N_v}\exp(\xi_{i'})$ for $i\in\mathcal N_v$, with positive floors protecting the logarithms.
We write $\hat p_v=(\hat p_{vi})_{i\in\mathcal N_v}$ for the distribution within camera $v$ and $\hat p=(\hat p_v)_{v\in\mathcal V}$ for all cameras.
Because $\hat p_v$ and $w_{\ell a}$ share attention, supervising $\hat p_v$ also trains the update allocation.

\subsection{Action-aware relevance supervision}
\label{sec:guidance}

We train the relevance prediction with two signals from demonstrated interactions: observed visual change and the current policy's action-loss sensitivity.
They provide different, imperfect spatial targets, available only during training.

\mypara{Observed-change target.}
Observed demonstration changes provide spatial interaction cues.
Let $X$ and $Z_F=(Z_{F,1},\dots,Z_{F,J})$ be the unsteered current and future latents from the same causal encoding, where $j=1,\dots,J$ indexes future latent times and $Z_F$ is also the future-loss target.
Each latent has $D_E$ channels per cell.
Our encoder $E$ is a causal video VAE: the current frame and eight recorded future frames form one nine-frame clip, yielding $X$ and two future temporal latents ($J=2$).
Let $k\in\mathcal K$ index cells on the latent grid of $X$ and $Z_F$ (the target grid), distinct from the current-grid index $c$ used for relevance prediction.
The channel vectors $X_k,Z_{F,jk}\in\mathbb R^{D_E}$ define the cellwise change $e_{jk}=D_E^{-1}\|Z_{F,jk}-X_k\|_1$.
Averaging squared changes gives the score for token $i$:
\begin{equation}
 b_i^{\mathrm{chg}}=\frac{1}{J}\sum_{j=1}^J\mathcal A_i(e_j^2).
 \label{eq:change}
\end{equation}
Here $e_j^2=(e_{jk}^2)_{k\in\mathcal K}$ is the squared-change field, and $\mathcal A_i$ averages that field over the target-grid area covered by current token $i$, using fractional overlap when resolutions differ.
Squaring before spatial and temporal averaging emphasizes large changes over small fluctuations.
We use fixed image coordinates, without object tracking or region alignment across frames.
To retain coverage beyond the strongest changes, we normalize non-negative scores $b=(b_i)_{i\in\mathcal N}$ within each camera and mix in a uniform distribution:
\begin{equation}
 \Pi_\rho(b)_{vi}=(1-\rho)\frac{b_i}{\sum_{i'\in\mathcal N_v}b_{i'}}+\frac{\rho}{|\mathcal N_v|},
 \label{eq:target}
\end{equation}
where $\rho\in(0,1)$ sets the uniform fraction.
A zero denominator returns the uniform distribution.
This gives the observed-change target $p^{\mathrm{chg}}=\Pi_\rho(b^{\mathrm{chg}})$, with $p^{\mathrm{chg}}_v$ its distribution over $\mathcal N_v$.
It captures robot and object motion over the action horizon, but also camera and appearance changes.

\mypara{Action-sensitivity target.}
Observed change can miss stationary destinations or static control cues.
Action-loss sensitivity provides a complementary signal: where prediction error relies on input features, which need not coincide with where the scene changes.
To capture these local dependencies, we compute the detached gradient $g=\operatorname{sg}(\nabla_z\mathcal L_{\mathrm{act}})$ on every fourth micro-batch and score each token as
\begin{equation}
 s_i=D_z^{-1}\|\operatorname{sg}(z_i)\odot g_i\|_1,
 \label{eq:sensitivity}
\end{equation}
where $g_i$ is the gradient slice for packed token $z_i$, $\nabla_z$ differentiates with respect to $z$, $\odot$ multiplies elementwise, and $\operatorname{sg}$ stops gradients.
Applying $\Pi_\rho$ to $s=(s_i)_{i\in\mathcal N}$ yields $p^{\mathrm{act}}=\Pi_\rho(s)$, with $p^{\mathrm{act}}_v$ its distribution over $\mathcal N_v$.
This score adapts gradient-times-input attribution~\cite{ancona2018towards} via absolute channel aggregation and camera-wise normalization, and adds policy-dependent sensitivity alongside observed change.
Detaching the target avoids second-order gradients.

\mypara{Relevance loss.}
Task losses ($\mathcal L_{\mathrm{act}}, \mathcal L_{\mathrm{fut}}$) alone weakly localize updates and face a gradient bottleneck at zero initialization of $\gamma_\ell, \psi_\ell$, updating $\gamma_\ell$ but not the gated attention and connector parameters. Directly supervising the pre-gating relevance readout $\hat p_v$ trains both from update~$0$, letting task losses progressively shape steering as gates open:
\begin{equation}
 \mathcal L_{\mathrm{rel}}=\frac{1}{|\mathcal V|}\sum_{v\in\mathcal V}
 \left[\mathrm{KL}(p^{\mathrm{chg}}_v\Vert\hat p_v)+\chi\,\mathrm{KL}(p^{\mathrm{act}}_v\Vert\hat p_v)\right],
 \label{eq:guide}
\end{equation}
where $\mathrm{KL}(\cdot\Vert\cdot)$ denotes Kullback--Leibler divergence over the tokens $\mathcal N_v$ of camera $v$, and $\chi\in\{0,1\}$ gates action sensitivity. We set $\chi=1$ on every fourth micro-batch and $\chi=0$ otherwise ($p^{\mathrm{chg}}_v$ alone). Future observations and detached gradients are only targets, never model inputs.

\subsection{Training and deployment}
\label{sec:deployment}

We optimize steering and the WAM through the loss
\begin{equation}
 \mathcal L=\mathcal L_{\mathrm{act}}+\lambda_{\mathrm f}\mathcal L_{\mathrm{fut}}+\lambda_{\mathrm r}\mathcal L_{\mathrm{rel}},
 \label{eq:objective}
\end{equation}
where $\lambda_{\mathrm f},\lambda_{\mathrm r}\geq0$ weight future prediction and relevance supervision.
Relevance controls only the steering weights and does not weight the future loss.
In our experiments, the matched fine-tuning baselines use the same $\lambda_{\mathrm f}$ to separate steering from changes in the prediction objective.

\mypara{Staged adaptation.}
Keeping the original visual and text encoders frozen throughout, we adapt a pretrained WAM in two stages.
First, for $T_{\mathrm s}$ updates, we train only the steering modules and context connectors with the predictor fixed, stabilizing steering before predictor adaptation.
Next, we unfreeze the predictor with linear warmup and a learning-rate multiplier $\eta_{\mathrm W}\in(0,1)$.
Fine-tuned baselines start at step $T_{\mathrm s}$ and are evaluated under the identical predictor initialization, data stream, objective, and predictor update count, but without \ourmethod's $T_{\mathrm s}$ steering-only updates, extra capacity, and longer training time (\suppmat).

\mypara{Deployment.}
Per action chunk, we build regions and context from the current images and instruction, run the steered encoder once, and feed its tokens with robot state to the WAM.
Inference needs no future frames, relevance targets, or backward passes, keeping base token counts and denoising schedules unchanged.
With fixed context size, steering cross-attention scales linearly with spatial positions~\cite{vaswani2017attention} and runs once outside denoising to avoid per-step cost.

\section{Experiments}\label{sec:experiments}

\subsection{Experimental setup}

We use the official RoboTwin~2.0 corpus~\cite{chen2025robotwin2}, comprising 50 manipulation tasks with 50 clean and 500 randomized demonstrations per task (27,500 trajectories in total).
Randomized scenes vary in background appearance, lighting, table height, and clutter.
Following the preprocessing of EfficientWAM~\cite{li2026efficientwam}, we discard 256 trajectories with joint angles beyond $\pm$4.0\,rad and train on all valid temporal windows of the remaining 27,244.

We evaluate all 50 tasks under the official clean (\textit{demo\_clean}) and randomized (\textit{demo\_randomized}) settings.
Each evaluated configuration runs 100 closed-loop episodes per task and setting (5,000 per setting and 10,000 overall).
All evaluations follow the benchmark's \textit{unseen} instruction split, scene-validity checks, and episode step limits. Token budgets and denoising schedules are specified per experiment.
We report only complete suites covering all 100 task--setting pairs.
Valid episodes vary across models after scene filtering, so evaluations are unpaired.

We measure success using the benchmark's task-specific completion checks within the episode step limit.
Clean and Random denote success rates (\%) averaged equally over the 50 tasks in each setting. 
Mean averages these two rates.
All gains are in percentage points, computed before rounding. 
We also report GFLOPs, peak GPU memory, and latency per policy step.
Latency covers preprocessing, region construction, steering, encoding, and denoising, measured with CUDA synchronization after ten warm-up calls.

Because \ourmethod alters what visual tokens encode rather than model size or token count, fair comparisons hold capacity and token budget fixed.
Our primary baseline is the 1B-parameter EfficientWAM~\cite{li2026efficientwam}, on which \ourmethod{} is built, evaluated both as released and fine-tuned without steering.
For context, we also include 5--8B WAMs on RoboTwin~2.0 (UWM~\cite{zhu2025uwm}, Motus~\cite{bi2025motus}, Fast-WAM~\cite{yuan2026fastwam}, Rolling-WAM~\cite{zhou2026rollingwamworldactionmodels}, and GigaWorld-Policy~\cite{ye2026gigaworld}), reported under their respective token budgets and evaluation setups.
With frozen Wan2.2 VAE~\cite{wan2025wan} and T5~\cite{raffel2020exploring} encoders, both the 60- and 240-future-token configurations use 120 current visual tokens across three camera views to predict eight future frames and 16 joint targets, retaining the original $[2,10]$ and $[10,10]$ schedules for $[T_{\mathrm v},T_{\mathrm a}]$ (video refreshes and action denoising steps), respectively.
We optimize \ourmethod{} with AdamW~\cite{loshchilov2019decoupled} (global batch size 128) for 80,000 updates: the first 10,000 train only the steering components with the predictor frozen, while the remaining 70,000 jointly update the WAM experts.
We also fine-tune EfficientWAM without steering from the same initialization and action statistics, joining the identical sample stream at step 10,000 to match the 70,000 expert updates and denoising schedules at each budget.
Both models use the same future loss ($\lambda_{\mathrm f}{=}0.1$), while \ourmethod{} adds relevance supervision ($\lambda_{\mathrm r}{=}0.05$).

\subsection{Quantitative results}\label{sec:comparison}

\begin{table}[t]
    \centering
    \footnotesize
    \providecommand{\gain}[1]{\textsubscript{\textcolor{gaingreen}{\textbf{#1}}}}
    \newcommand{\bestmain}[1]{\textbf{#1}}
\caption{RoboTwin~2.0 success (\%). Main comparison: \ourmethod{} against EfficientWAM with the same parameters and token budget. Upper block: published results of larger WAMs, for context.
\#Vis. tokens: future visual tokens at inference. --: not reported.}
    \vspace{-3mm}
    \label{tab:published}
    \tabcolsep 2.1pt
    \renewcommand{\arraystretch}{.95}
    \begin{tabular}{lccccc}
        \toprule
        \textbf{Method} & Params & \#Vis. tokens & Clean & Rand. & Mean \\
        \midrule
        \rowcolor{perffinetuned}
        \multicolumn{6}{l}{\textit{Context: published results of larger WAMs}} \\
        UWM\venuetag{RSS'25}~\cite{zhu2025uwm} & 5.0B & 147 & 81.7 & 78.6 & 80.2 \\
        Motus\venuetag{CVPR'26}~\cite{bi2025motus} & ${\approx}8.0$B & 240 & 88.7 & 87.0 & 87.9 \\
        Fast-WAM\venuetag{arXiv'26}~\cite{yuan2026fastwam} & 6.0B & 0 & 91.9 & 91.8 & 91.9 \\
        Rolling-WAM\venuetag{arXiv'26}~\cite{zhou2026rollingwamworldactionmodels} & ${\approx}6.0$B & -- & 93.5 & 93.0 & 93.3 \\
        GigaWorld-Policy\venuetag{arXiv'26}~\cite{ye2026gigaworld} & 5.0B & -- & 86.4 & 85.0 & 85.7 \\
        \midrule
        \rowcolor{perfgeneralist}
        \multicolumn{6}{l}{\textit{Main comparison: same parameters and token budget}} \\
        EfficientWAM\venuetag{arXiv'26}~\cite{li2026efficientwam} & \multirow{3}{*}{1.0B} & \multirow{3}{*}{240} & 84.2 & 84.2 & 84.2 \\
        \quad fine-tuned & & & 83.5 & 83.9 & 83.7 \\
        \rowcolor{rarerow}
        \quad + \textbf{\ourlabel} & & & \bestmain{84.7} & \bestmain{85.2} & \bestmain{85.0} \\
        \midrule
        EfficientWAM\venuetag{arXiv'26}~\cite{li2026efficientwam} & \multirow{3}{*}{1.0B} & \multirow{3}{*}{60} & 81.8 & 77.8 & 79.8 \\
        \quad fine-tuned & & & 82.7 & 78.8 & 80.8 \\
        \rowcolor{rarerow}
        \quad + \textbf{\ourlabel} & & & \bestmain{83.5} & \bestmain{80.5} & \bestmain{82.0} \\
        \bottomrule
    \end{tabular}
\end{table}

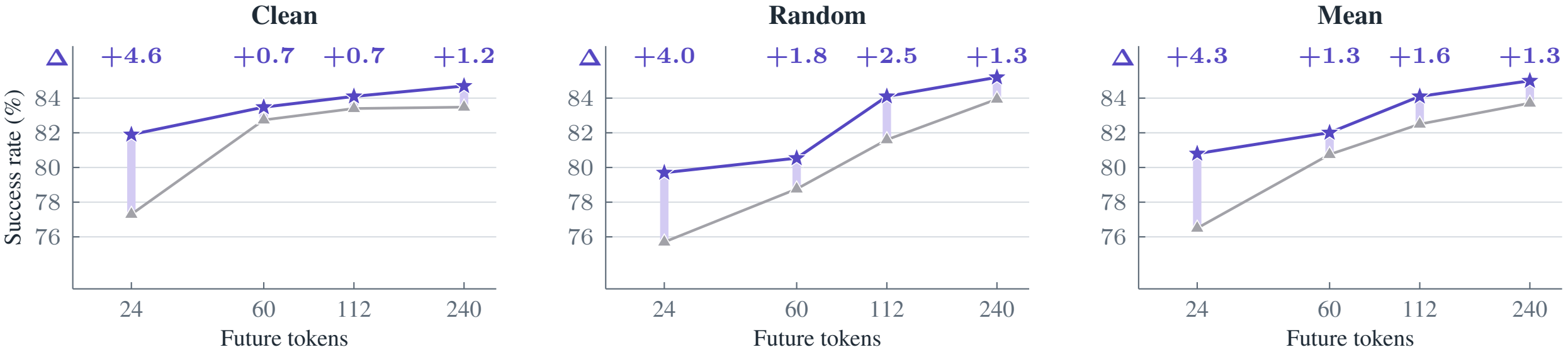
\begin{figure*}[t]
\centering
\definecolor{btctrl}{HTML}{A2A2A8}
\definecolor{btours}{HTML}{5547C2}
\definecolor{btgrid}{HTML}{D9DEE3}
\definecolor{btink}{HTML}{1E2A35}
\definecolor{btmuted}{HTML}{5E6B78}
\definecolor{btgain}{HTML}{5547C2}
\definecolor{btgainbar}{HTML}{D3CBF3}
\pgfdeclareplotmark{btstar}{%
  \pgfpathmoveto{\pgfqpoint{0.000\pgfplotmarksize}{1.000\pgfplotmarksize}}%
  \pgfpathlineto{\pgfqpoint{-0.247\pgfplotmarksize}{0.340\pgfplotmarksize}}%
  \pgfpathlineto{\pgfqpoint{-0.951\pgfplotmarksize}{0.309\pgfplotmarksize}}%
  \pgfpathlineto{\pgfqpoint{-0.399\pgfplotmarksize}{-0.130\pgfplotmarksize}}%
  \pgfpathlineto{\pgfqpoint{-0.588\pgfplotmarksize}{-0.809\pgfplotmarksize}}%
  \pgfpathlineto{\pgfqpoint{-0.000\pgfplotmarksize}{-0.420\pgfplotmarksize}}%
  \pgfpathlineto{\pgfqpoint{0.588\pgfplotmarksize}{-0.809\pgfplotmarksize}}%
  \pgfpathlineto{\pgfqpoint{0.399\pgfplotmarksize}{-0.130\pgfplotmarksize}}%
  \pgfpathlineto{\pgfqpoint{0.951\pgfplotmarksize}{0.309\pgfplotmarksize}}%
  \pgfpathlineto{\pgfqpoint{0.247\pgfplotmarksize}{0.340\pgfplotmarksize}}%
  \pgfpathclose\pgfusepathqfillstroke}
\begin{tikzpicture}
\begin{groupplot}[
  group style={group size=3 by 1, horizontal sep=1.15cm},
  scale only axis, width=4.45cm, height=2.55cm,
  xmode=log, xmin=16, xmax=300, ymin=73, ymax=87,
  xtick={24,60,112,240}, xticklabels={24,60,112,240}, minor xtick={},
  ytick={76,78,80,82,84},
  axis x line*=bottom, axis y line*=left,
  axis line style={btmuted, line width=0.4pt, -},
  tick style={btmuted, line width=0.4pt}, major tick length=2pt,
  tick label style={font=\scriptsize, text=btmuted},
  label style={font=\scriptsize, text=btink},
  xlabel={Future tokens}, xlabel style={yshift=3pt}, ylabel style={yshift=-4pt},
  ymajorgrids, major grid style={btgrid, line width=0.4pt},
  title style={font=\footnotesize\bfseries, text=btink, at={(0.5,1)}, anchor=south, yshift=-3pt},
  clip=false,
]
\nextgroupplot[title={Clean}, ylabel={Success rate (\%)}]
\addplot[btgainbar, line width=2.5pt, forget plot] coordinates {(24,77.30) (24,81.90)};
\addplot[btgainbar, line width=2.5pt, forget plot] coordinates {(60,82.74) (60,83.48)};
\addplot[btgainbar, line width=2.5pt, forget plot] coordinates {(112,83.40) (112,84.10)};
\addplot[btgainbar, line width=2.5pt, forget plot] coordinates {(240,83.48) (240,84.70)};
\addplot[btctrl, line width=0.8pt, mark=triangle*, mark size=2.4pt, mark options={fill=btctrl, draw=white, line width=0.3pt}] coordinates {(24,77.30) (60,82.74) (112,83.40) (240,83.48)};
\addplot[btours, line width=0.9pt, mark=btstar, mark size=3.1pt, mark options={fill=btours, draw=white, line width=0.3pt}] coordinates {(24,81.90) (60,83.48) (112,84.10) (240,84.70)};
\node[font=\scriptsize\boldmath, text=btgain] at (axis cs:24,86.35) {$+4.6$};
\node[font=\scriptsize\boldmath, text=btgain] at (axis cs:60,86.35) {$+0.7$};
\node[font=\scriptsize\boldmath, text=btgain] at (axis cs:112,86.35) {$+0.7$};
\node[font=\scriptsize\boldmath, text=btgain] at (axis cs:240,86.35) {$+1.2$};
\node[font=\scriptsize\boldmath, text=btgain, anchor=east] at (axis cs:17,86.35) {$\Delta$};
\nextgroupplot[title={Random}]
\addplot[btgainbar, line width=2.5pt, forget plot] coordinates {(24,75.70) (24,79.70)};
\addplot[btgainbar, line width=2.5pt, forget plot] coordinates {(60,78.76) (60,80.54)};
\addplot[btgainbar, line width=2.5pt, forget plot] coordinates {(112,81.60) (112,84.10)};
\addplot[btgainbar, line width=2.5pt, forget plot] coordinates {(240,83.94) (240,85.20)};
\addplot[btctrl, line width=0.8pt, mark=triangle*, mark size=2.4pt, mark options={fill=btctrl, draw=white, line width=0.3pt}] coordinates {(24,75.70) (60,78.76) (112,81.60) (240,83.94)};
\addplot[btours, line width=0.9pt, mark=btstar, mark size=3.1pt, mark options={fill=btours, draw=white, line width=0.3pt}] coordinates {(24,79.70) (60,80.54) (112,84.10) (240,85.20)};
\node[font=\scriptsize\boldmath, text=btgain] at (axis cs:24,86.35) {$+4.0$};
\node[font=\scriptsize\boldmath, text=btgain] at (axis cs:60,86.35) {$+1.8$};
\node[font=\scriptsize\boldmath, text=btgain] at (axis cs:112,86.35) {$+2.5$};
\node[font=\scriptsize\boldmath, text=btgain] at (axis cs:240,86.35) {$+1.3$};
\node[font=\scriptsize\boldmath, text=btgain, anchor=east] at (axis cs:17,86.35) {$\Delta$};
\nextgroupplot[title={Mean}]
\addplot[btgainbar, line width=2.5pt, forget plot] coordinates {(24,76.50) (24,80.80)};
\addplot[btgainbar, line width=2.5pt, forget plot] coordinates {(60,80.75) (60,82.01)};
\addplot[btgainbar, line width=2.5pt, forget plot] coordinates {(112,82.50) (112,84.10)};
\addplot[btgainbar, line width=2.5pt, forget plot] coordinates {(240,83.71) (240,85.00)};
\addplot[btctrl, line width=0.8pt, mark=triangle*, mark size=2.4pt, mark options={fill=btctrl, draw=white, line width=0.3pt}] coordinates {(24,76.50) (60,80.75) (112,82.50) (240,83.71)};
\addplot[btours, line width=0.9pt, mark=btstar, mark size=3.1pt, mark options={fill=btours, draw=white, line width=0.3pt}] coordinates {(24,80.80) (60,82.01) (112,84.10) (240,85.00)};
\node[font=\scriptsize\boldmath, text=btgain] at (axis cs:24,86.35) {$+4.3$};
\node[font=\scriptsize\boldmath, text=btgain] at (axis cs:60,86.35) {$+1.3$};
\node[font=\scriptsize\boldmath, text=btgain] at (axis cs:112,86.35) {$+1.6$};
\node[font=\scriptsize\boldmath, text=btgain] at (axis cs:240,86.35) {$+1.3$};
\node[font=\scriptsize\boldmath, text=btgain, anchor=east] at (axis cs:17,86.35) {$\Delta$};
\end{groupplot}
\end{tikzpicture}
\vspace{-3mm}
\caption{Training at each future-token budget (success, \%).
\markwam~EfficientWAM, fine-tuned without steering. \markours~\ourlabel. Panels: Clean, Random and Mean. \gaincell{\Delta}: \ourmethod's gain in percentage points.}
\label{fig:budget_training}
\vspace{-2mm}
\end{figure*}

\mypara{Comparison with matched baselines.}
At 60 and 240 future tokens, \ourmethod reaches 82.0\% and 85.0\% mean success, exceeding EfficientWAM fine-tuned without steering by approximately 1.3 points at both budgets (\cref{tab:published}).
At 60 tokens, the gain is larger in randomized scenes (1.8 points) than in clean scenes (0.7 points).
At 240 tokens, continued fine-tuning alone lowers the mean success of EfficientWAM from 84.2\% to 83.7\%, unlike at 60 tokens.
\ourmethod recovers this loss and reaches 85.0\%, 0.8 points above released EfficientWAM, improving success in both clean (84.7\% vs.\ 84.2\%) and randomized scenes (85.2\% vs.\ 84.2\%).
Both models follow one training and evaluation protocol.

\mypara{Accuracy across future-token budgets.}
\Cref{fig:budget_training} compares matched pairs trained at 24, 60, 112 and 240 future tokens, with 120 current tokens throughout.
\ourmethod improves success in both settings at every budget, and its gain peaks at the smallest budget, from 1.3--1.6 points at 60--240 tokens to 4.3 points at 24.
From 60 to 24 tokens, fine-tuned EfficientWAM loses more than 4 points of mean success, whereas \ourmethod loses 1.2 and matches the 60-token baseline (80.8\%).
Likewise, \ourmethod with 112 tokens (84.1\%) exceeds the 240-token fine-tuned baseline (83.7\%) and nearly matches released EfficientWAM with 240 tokens (84.2\%).
Steering thus reaches the baseline's success with less than half the future tokens.
This is consistent with steered current tokens carrying more action-relevant information, which matters most with few future tokens.

\begin{table}[t]
    \centering
    \footnotesize
    \caption{Fewer denoising steps at 60 future tokens.
    Mean: success (\%). ms: policy-step latency on A800. EfficientWAM is fine-tuned without steering. \gaincell{\Delta}: \ourmethod's gain in points. Bold/italic: best/second-best mean success across both models.}
    \vspace{-3mm}
    \label{tab:budget}
    \tabcolsep 6pt
    \renewcommand{\arraystretch}{.95}
    \begin{tabular}{crrrrrr}
        \toprule
        & & \multicolumn{2}{c}{\textcolor[HTML]{6F6F72}{\textbf{EfficientWAM}}} & \multicolumn{2}{c}{\textcolor{rarepurple}{\textbf{\ourmethod}}} & \\
        \cmidrule(lr){3-4} \cmidrule(lr){5-6}
        $[T_{\mathrm v},T_{\mathrm a}]$ & GFLOPs & Mean & ms & Mean & ms & \gaincell{\Delta} \\
        \midrule
        $[2,10]$ & 1492.0 & 80.8 & 240.5 & \perfbestcell{82.0} & 264.1 & \gaincell{+1.3} \\
        $[1,10]$ & 1063.0 & 79.5 & 199.8 & 80.2 & 222.3 & \gaincell{+0.7} \\
        $[2,5]$ & 1461.0 & 80.5 & 172.8 & \perfsecondcell{81.6} & 195.6 & \gaincell{+1.1} \\
        \bottomrule
    \end{tabular}
    \vspace{-2mm}
\end{table}

\mypara{Results with fewer denoising steps.}
We next ask whether the gain persists with fewer denoising steps.
With 60 future tokens and $[T_{\mathrm v},T_{\mathrm a}]=[2,10]$, we halve either video refreshes to $[1,10]$ or action denoising steps to $[2,5]$, without retraining (\cref{tab:budget}).
The listed GFLOPs are for fine-tuned EfficientWAM, to which \ourmethod adds 5.8 at each schedule.
With five action denoising steps, \ourmethod retains 81.6\% mean success, a drop of 0.4 points, while latency falls by 25.9\%, from 264.1 to 195.6\,ms.
Fine-tuned EfficientWAM follows the same pattern: a 0.3-point drop with 28.1\% lower latency, from 240.5 to 172.8\,ms.
Halving video refreshes costs more, reducing success by 1.8 points for \ourmethod and 1.3 for the fine-tuned baseline.
Steering stays ahead under both reductions, by 1.1 points at $[2,5]$ and 0.7 at $[1,10]$.

\begin{table}[t]
    \centering
    \footnotesize
    \caption{Inference cost per policy step (BF16, 60 future tokens, $[2,10]$).
    Released/Fine-tuned: EfficientWAM before/after fine-tuning without steering. Upper: controlled GB10 benchmark. Lower: closed-loop A800 evaluation. --: not applicable.}
    \vspace{-3mm}
    \label{tab:efficiency}
    \tabcolsep 1.7pt
    \renewcommand{\arraystretch}{.95}
    \begin{tabular}{lrrrrr}
        \toprule
        & \multicolumn{3}{c}{\textcolor{perfseg}{\textbf{Latency (ms)}}} & \multicolumn{2}{c}{\textcolor{perfseg}{\textbf{GFLOPs}}} \\
        \cmidrule(lr){2-4} \cmidrule(l){5-6}
        \textbf{Component} & Released & \shortstack{Fine-\\tuned} & \textcolor{rarepurple}{\textbf{\ourcell}} & EfficientWAM & \textcolor{rarepurple}{\textbf{\ourcell}} \\
        \midrule
        \rowcolor{perffinetuned}
        \multicolumn{6}{l}{\textit{Controlled benchmark, one GB10 GPU}} \\
        Regions, context (CPU) & -- & -- & 8.5 & -- & 0.2 \\
        Steering and prompts & -- & -- & 6.9 & -- & 5.7 \\
        Current-frame encoding & 40.8 & 39.6 & 40.4 & 571.2 & 571.2 \\
        Video-refresh steps & 83.4 & 84.0 & 83.2 & 871.3 & 871.3 \\
        Action-only steps & 52.3 & 52.5 & 53.6 & 49.5 & 49.5 \\
        Complete policy step & 181.4 & 178.9 & 195.4 & 1492.0 & 1497.8 \\
        \cmidrule(lr){1-6}
        Peak memory (GiB) & 15.7 & 15.6 & 15.6 & -- & -- \\
        Peak w/o T5 (GiB) & 5.1 & 5.0 & 5.0 & -- & -- \\
        Parameters & 1.0B & 1.0B & +5.6M & -- & -- \\
        \rowcolor{perfgeneralist}
        \multicolumn{6}{l}{\textit{Closed loop, A800 GPUs}} \\
        Latency (ms) & 241.2 & 240.5 & 264.1 & -- & -- \\
        Peak memory (GiB) & 17.1 & 17.1 & 17.1 & -- & -- \\
        \bottomrule
    \end{tabular}
    \vspace{-2mm}
\end{table}

\mypara{Computational cost.}
At 60 future tokens, steering adds 5.6M parameters and 5.8 GFLOPs (+0.4\%) per policy step (for scale, current-frame encoding and video refreshes require 571 and 871 GFLOPs, respectively).
In our controlled GB10 benchmark (fixing hardware, tensor shapes, and runtime with cached T5 embeddings, see \cref{tab:efficiency}), \ourmethod increases policy-step latency by 9.2\% (+16.5\,ms, from 178.9 to 195.4\,ms) over fine-tuned EfficientWAM and by 14.0\,ms over released EfficientWAM.
Component profiling attributes 8.5\,ms to CPU superpixels and context construction and 6.9\,ms to steering modules and visual prompts (component timings need not sum to full-step latency).
Peak memory is 15.6\,GiB for both the fine-tuned baseline and \ourmethod. The resident T5 encoder accounts for roughly 10.6 of 15.6\,GiB, leaving all three models near 5\,GiB without T5.
In closed-loop A800 evaluation (averaged over each complete suite), latency rises by 9.8\% (240.5 to 264.1\,ms), with both models peaking at 17.1\,GiB.
Because steering runs once per policy step outside the denoising loop, its cost does not grow with the schedule: across the three schedules in \cref{tab:budget}, it adds 22.5--23.6\,ms of A800 latency, and its 5.8 GFLOPs stay below 0.6\% of the per-step total.

\subsection{Qualitative results}
\begin{figure*}[t]
\centering
\input{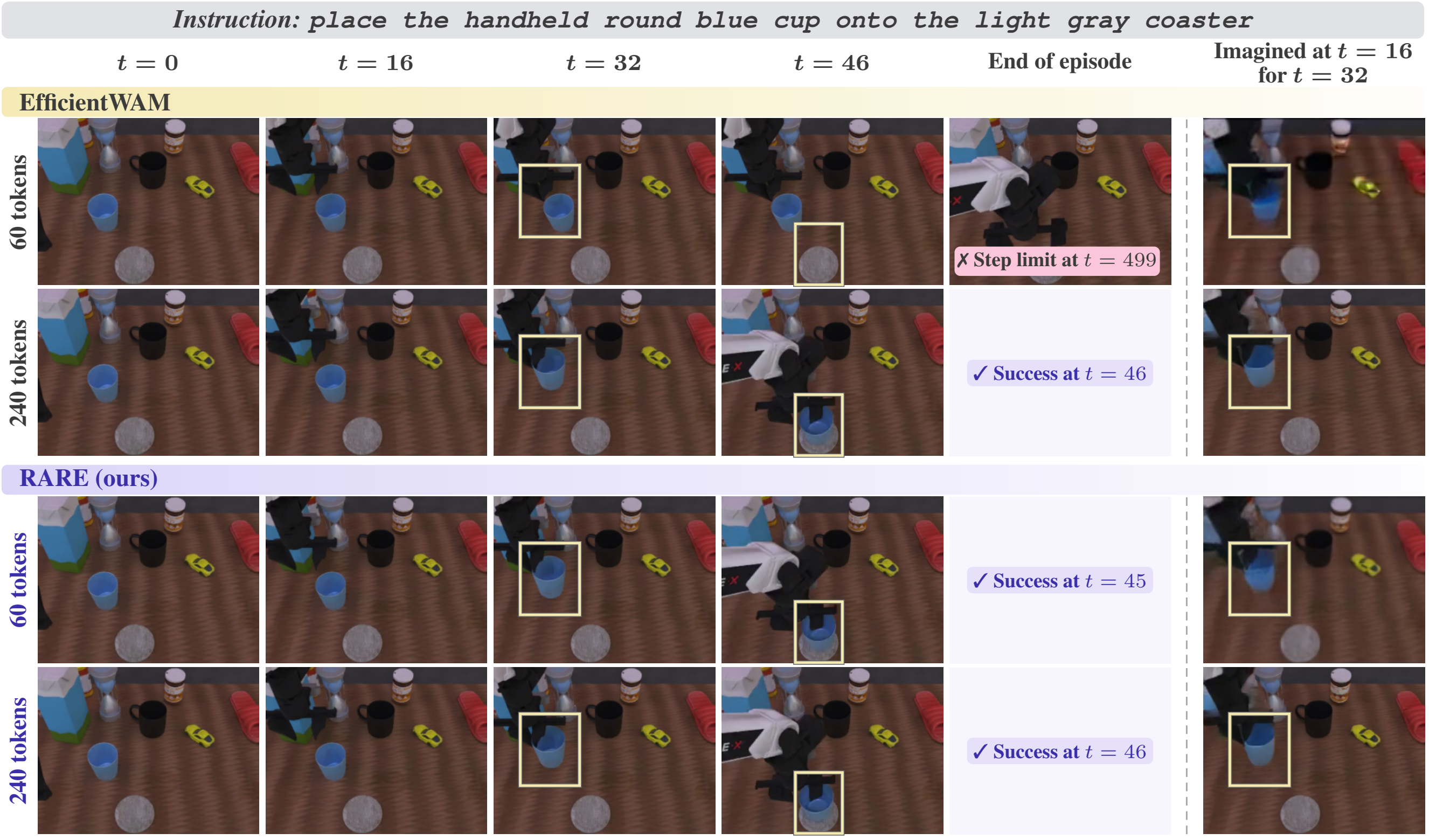}
\vspace{-5mm}
\caption{A randomized \textit{place\_empty\_cup} rollout (head view, $t$: recorded step index).
The last column shows the $t=32$ view imagined at $t=16$. Boxes mark grasp and placement.
A row that finishes before $t=46$ shows its final frame there.}
\label{fig:qualitative}
\end{figure*}

\Cref{fig:qualitative} compares rollouts in the same randomized \textit{place\_empty\_cup} scene under identical instructions.
With 60 future tokens, both models reach the cup by $t=32$, but only \ourmethod lifts it and places it on the coaster at $t=45$, whereas EfficientWAM leaves it on the table and reaches the step limit.
With 240 tokens, both models succeed at $t=46$.
All rows imagine similarly blurred views at $t=32$, so the difference lies in the executed grasp, not in the prediction.

\begin{figure}[t]
\centering
\input{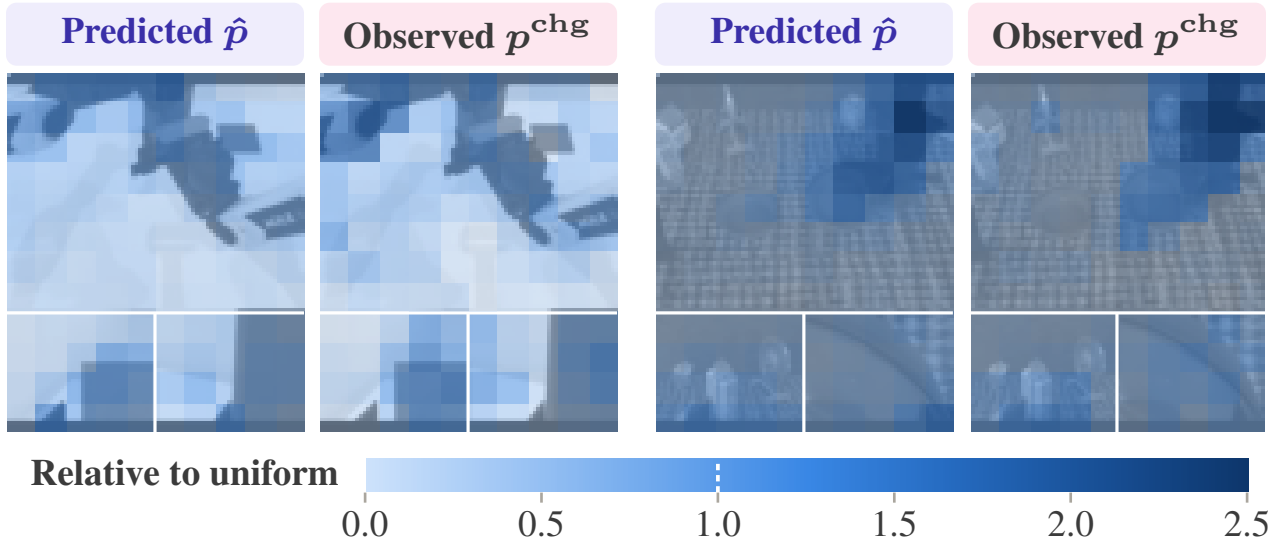}
\vspace{-7mm}
\caption{Predicted relevance $\hat p$ and observed change $p^{\mathrm{chg}}$ on \textit{handover\_block} (left) and \textit{stack\_bowls\_three} (right).
Head view above wrist views. Darker cells exceed uniform mass.
From the current frame alone, $\hat p$ highlights the regions that later change.}
\label{fig:relevance_main}
\end{figure}

\Cref{fig:relevance_main} visualizes where steering acts.
Like the observed-change target, the relevance predicted from the steering attention concentrates on the arm and the region into which it moves, while most of the static background stays below uniform.
This prediction uses only the current frame and instruction, whereas the target requires recorded future frames.
\suppmat{} shows more rollouts and maps.

\subsection{Ablation study}
\label{sec:ablations}

We ablate future-loss weighting, relevance supervision, and visual prompts at $60$ future tokens.

\begin{table}[t]
    \centering
    \footnotesize
    \newcommand{\cmark}{\textcolor{gaingreen}{\ding{51}}}
    \caption{Ablations of \ourmethod at 60 future tokens.
    wL: \ourmethod with relevance-weighted future loss (Wt.). Sup.: relevance supervision. Bold/italic: best/second-best result in each success column.
    }
    \vspace{-3mm}
    \label{tab:components}
    \tabcolsep 2.7pt
    \renewcommand{\arraystretch}{1.0}
    \begin{tabular}{lcccccc}
        \toprule
        & \multicolumn{3}{c}{\textcolor{perfseg}{\textbf{Configuration}}} & \multicolumn{3}{c}{\textcolor{perfseg}{\textbf{Success (\%)}}} \\
        \cmidrule(lr){2-4} \cmidrule(l){5-7}
        \textbf{Variant} & Prompts & Sup. & Wt. & Clean & Rand. & Mean \\
        \midrule
        \rowcolor{perffinetuned}
        \multicolumn{7}{l}{\textit{Baseline and final method}} \\
        EfficientWAM (fine-tuned) &  &  &  & 82.7 & 78.8 & 80.8 \\
        \rowcolor{rarerow}
        \textbf{\ourlabel} & \cmark & \cmark &  & \perfsecondcell{83.5} & \perfbestcell{80.5} & \perfbestcell{82.0} \\
        \rowcolor{perfgeneralist}
        \multicolumn{7}{l}{\textit{Weighted-loss reference and ablations}} \\
        wL & \cmark & \cmark & \cmark & 83.2 & \perfsecondcell{80.1} & \perfsecondcell{81.7} \\
        \quad w/o supervision & \cmark &  & \cmark & 82.5 & 79.8 & 81.1 \\
        \quad w/o prompts &  & \cmark & \cmark & \perfbestcell{83.6} & 79.5 & 81.5 \\
        \bottomrule
    \end{tabular}
\end{table}

\mypara{Future-loss weighting.}
\Cref{tab:components} compares \ourmethod with wL, which weights the future loss by detached predicted relevance.
With architecture, targets, initialization, sample stream, and training schedule held fixed, the unweighted future loss outperforms relevance weighting ($82.0\%$ \vs $81.7\%$ mean success rate).
We thus keep the future loss unweighted in \ourmethod. The component-removal ablations reported below were run on wL and use it as the reference.

\mypara{Relevance supervision.}
Removing the observed-change and action-sensitivity targets from wL, while retaining its relevance-weighted future loss, lowers mean success from $81.7\%$ to $81.1\%$ (a $0.5$-point drop before rounding), with lower success in both clean and randomized scenes. One possible explanation is that the targets provide complementary spatial cues: observed change highlights where the demonstration changes the scene, while action sensitivity highlights which visual features affect action prediction. The relevance-weighted future loss does not fully replace these cues: its detached weights scale the prediction loss but do not teach the relevance predictor where to steer.

\mypara{Visual prompts.}
Removing visual prompts from wL lowers randomized success from $80.1\%$ to $79.5\%$, while clean success rises slightly from $83.2\%$ to $83.6\%$. Prompts thus appear most useful in randomized scenes, where clutter, lighting and background changes make objects harder to locate.

\section{Conclusion}
\label{sec:conclusion}
We introduced \ourmethod{}, which steers a frozen encoder with bounded, instruction-conditioned feature rotations and learns where to steer from demonstrations, making each token more informative for the instructed action.
Across all $50$ RoboTwin~2.0 tasks, it improves mean success over matched fine-tuning at every future-token budget, with 0.4\% more FLOPs, $\approx$10\% more latency, and unchanged token counts and peak memory.
The gain is largest at the tightest budget: with 24 future tokens, \ourmethod{} matches the 60-token baseline, and with 112 it exceeds the 240-token baseline.
Steering what each token encodes thus complements reducing how many tokens a compact WAM uses.

\mypara{Limitations and future work.}
Our label-free targets are demonstration-derived proxies rather than verified action relevance, and the action-sensitivity cadence is not ablated.
Gradients through the frozen encoder make training slower than fine-tuning without steering.
Future work will extend \ourmethod{} to physical robots and other WAMs, and could add semantic priors for static scenes.

  \FloatBarrier

{
    \small
    \bibliographystyle{ieeenat_fullname}
    \bibliography{main}
}

\clearpage
\setcounter{page}{1}
\renewcommand{\thepage}{S\arabic{page}}
\appendix
\maketitlesupplementary
\clubpenalty=10000
\widowpenalty=10000
\displaywidowpenalty=10000
\setcounter{table}{0}\renewcommand{\thetable}{S\arabic{table}}\renewcommand{\theHtable}{S\arabic{table}}
\setcounter{figure}{0}\renewcommand{\thefigure}{S\arabic{figure}}\renewcommand{\theHfigure}{S\arabic{figure}}
\setcounter{equation}{0}\renewcommand{\theequation}{S\arabic{equation}}\renewcommand{\theHequation}{S\arabic{equation}}
\renewcommand{\thealgorithm}{S\arabic{algorithm}}
\crefname{figure}{Fig.}{Figs.}
\Crefname{figure}{Fig.}{Figs.}
\crefname{table}{Tab.}{Tabs.}
\Crefname{table}{Tab.}{Tabs.}
\crefname{section}{Sec.}{Secs.}
\Crefname{section}{Sec.}{Secs.}
\crefname{equation}{Eq.}{Eqs.}
\Crefname{equation}{Eq.}{Eqs.}
\crefname{algorithm}{Alg.}{Algs.}
\Crefname{algorithm}{Alg.}{Algs.}
\renewcommand{\crefrangeconjunction}{--}

This supplement covers implementation, training, evaluation, results, design controls, diagnostics and rollouts.{}
Prefix S marks supplementary items; other numbers refer to the main paper.

\begingroup
\newcommand{\suppentry}[2]{\par\noindent\hspace*{#1}\ref*{#2}\hspace{1em}\nameref*{#2}\dotfill\pageref{#2}}
\smallskip\noindent\textbf{Contents}\par\smallskip
\suppentry{0pt}{sec:suppl_method}
\suppentry{1.5em}{sec:suppl_steering}
\suppentry{1.5em}{sec:suppl_future}
\suppentry{0pt}{sec:suppl_training}
\suppentry{0pt}{sec:suppl_protocol}
\suppentry{1.5em}{sec:suppl_analyses}
\suppentry{0pt}{sec:suppl_results}
\suppentry{1.5em}{sec:suppl_patterns}
\suppentry{0pt}{sec:suppl_controls}
\suppentry{0pt}{sec:suppl_diagnostics}
\suppentry{0pt}{sec:suppl_rollouts}
\par\medskip
\endgroup
\section{Method details}
\label{sec:suppl_method}

\begin{table*}[t]
    \centering
    \footnotesize
    \caption{\emph{Notation.}
    Encoder positions, latent cells and WAM tokens use distinct grids.}
    \vspace{-3mm}
    \label{tab:notation}
    \renewcommand{\arraystretch}{0.95}
    \begin{tabular}{@{}p{0.21\textwidth}>{\raggedright\arraybackslash}p{0.76\textwidth}@{}}
        \toprule
        \textbf{Symbol} & \textbf{Definition} \\
        \midrule
        \rowcolor{perffinetuned}
        \multicolumn{2}{@{}l@{}}{\textit{Base WAM and observation grids}} \\
        $t;\ o_t,u,q_t$ & Robot step; current multi-camera images, instruction-token embeddings, robot state. \\
        $\mathcal V;\ v;\ R_v,R;\ r$ & Camera set and index; sets of current-region indices per camera and their union; region index. \\
        $E,E_\theta;\ \theta$ & Frozen visual encoder, encoder augmented by steering; added trainable parameters. The operator $\operatorname{pack}$ concatenates latent cells into fixed spatial patches. \\
        $\mathcal N_v,\mathcal N;\ i;\ z^0,z;\ z_i^0,z_i;\ D_z$ & Current-token index sets, token index; unsteered/steered packed sequences and token vectors; dimension. \\
        $Y_F,Z_F;\ A;\ \hat Z_F,\hat A$ & Recorded future images and their frozen latent targets; normalized demonstration action chunk; predicted future latents and action chunk (\cref{fig:overview}), trained through flow velocities built from $Z_F$ and $A$. \\
        $X,Z_{F,j};\ j,J,D_E;\ \mathcal K,k$ & Unsteered current and $j$-th future latents; future-time index, count and channel width; target-grid cells and index. \\
        \rowcolor{perfgeneralist}
        \multicolumn{2}{@{}l@{}}{\textit{Instruction-conditioned encoder steering}} \\
        $f_r,\zeta_r;\ \tilde u,\tilde r_r;\ D_C$ & Region appearance and geometry; projected instruction and region tokens; context width. \\
        $\phi_{\mathrm{text}},\phi_{\mathrm{rgb}},\phi_{\mathrm{geom}};\ C,C_\ell$ & Context connectors for instruction, appearance and geometry; base context and context at module $\ell$. \\
        $S_\ell;\ \ell,L;\ \mathcal I_\ell,a;\ D_\ell$ & Steering module; module index and count; its valid-position set and spatial index; feature width. \\
        $x_{\ell a},U_{\ell a},d_{\ell a},h_{\ell a},x'_{\ell a}$ & Incoming feature (also $x$), cross-attention update, tangent component, proposal, norm-restored output. \\
        $\gamma_\ell,\psi_\ell,\kappa;\ \vartheta_{\ell a}$ & Learned gate parameter, bounded effective gate, gate bound; signed local rotation angle. \\
        $m_{\ell a},\alpha_{\ell a};\ \pi_{\ell ar}$ & Instruction-attention mass and spatially normalized mass; valid-area fraction overlapping region $r$. \\
        $n_{\ell r},N_{\ell v}$ & Region area and total camera area on the module's feature grid. \\
        $\mathrm{TF}_{\ell r},\mathrm{IDF}_{\ell r},\omega_{\ell r},\delta_{\ell r}$ & Pooled attention mass, inverse-area factor, positive region score, relative region density. \\
        $c_{\mathrm{IDF}},\epsilon,\beta;\ w_{\ell a},w_{\min},w_{\max}$ & Inverse-area cap, score floor, uniform/density mixing coefficient; steering weight and bounds. \\
        $k_{\mathrm p},P_\ell$ & Maximum prompt count and projected prompt sequence passed from module $\ell$ to module $\ell+1$. \\
        $H;\ U_\ell,m_\ell,w_\ell,\pi_\ell$ & Working feature tensor in \cref{alg:steering}; updates, masses, steering weights and overlaps on the grid of module $\ell$. \\
        $W^{o}_{\ell};\ \mathrm{attn},\mathrm{RMS}$ & Conventional-adapter output projection (\cref{sec:suppl_controls}) with gate parameter $\gamma_\ell$; cross-attention and root-mean-square operators. \\
        \rowcolor{perffinetuned}
        \multicolumn{2}{@{}l@{}}{\textit{Relevance prediction and supervision}} \\
        $\mathcal M,c,\mathcal G_i,\bar m_c$ & Relevance-readout module set, current-grid cell index, valid current cells of token $i$, mean attention mass. \\
        $\nu,\xi_i;\ \hat p_{vi},\hat p_v,\hat p$ & Learned exponent and token log-score; token probability, camera distribution and collection across cameras. \\
        $e_{jk},e_j,e_j^2;\ \mathcal A_i,b_i^{\mathrm{chg}}$ & Channel-mean absolute change at target cell $k$ and its (squared) field at time $j$; area averaging, token change score. \\
        $b=(b_i),s=(s_i);\ \rho,\Pi_\rho$ & Nonnegative scores passed to target normalization and the sensitivity-score vector; uniform-mixture coefficient and camera-wise normalization operator. \\
        $g,g_i$ & Detached action-loss gradient with respect to packed latents and its vector for token $i$. \\
        $p^{\mathrm{chg}},p^{\mathrm{act}};\ \chi\in\{0,1\}$ & Detached targets; subscript $v$ restricts each to camera $v$. The indicator is one when sensitivity is computed. \\
        \rowcolor{perfgeneralist}
        \multicolumn{2}{@{}l@{}}{\textit{Objectives, training, inference and evaluation}} \\
        $\mathcal L_{\mathrm{act}},\mathcal L_{\mathrm{fut}},\mathcal L_{\mathrm{rel}},\mathcal L$ & Action loss, future loss (both flow matching in our instantiation), relevance loss, total objective. \\
        $\lambda_{\mathrm f},\lambda_{\mathrm r};\ T_{\mathrm s},\eta_{\mathrm W}$ & Loss coefficients; steering-only updates and WAM predictor learning-rate multiplier. \\
        $T_{\mathrm v},T_{\mathrm a};\ N_{\mathrm F}$ & Video refreshes and action denoising steps; future-token count at which a 60-token model is evaluated without retraining. \\
        $y_{\tau,\sigma,e};\ \tau,\sigma,e;\ \mathrm{SR}_\sigma,\mathrm{Mean}$ & Success outcome; task, setting and episode indices; success rate in setting $\sigma$ and its two-setting mean. \\
        $p_{\mathrm A,\sigma},p_{\mathrm B,\sigma},n;\ \mathrm{SE},p$ & Success proportions of models A and B over $n$ episodes; standard error of their difference; sign-test $p$-value. \\
        \gaincell{\Delta},\ $\Delta$ & Success difference in points: gain of \ourmethod over the fine-tuned baseline; a control's difference from \ourmethod. \\
        \bottomrule
    \end{tabular}
\end{table*}

\noindent\textbf{Mathematical conventions.}
\Cref{tab:notation} collects the symbols of the method, its evaluation and the design controls.
Losses average over the training batch, and $\mathrm{KL}$ denotes Kullback--Leibler divergence.
A hat marks a prediction, a tilde a projected context token, a bar an average and superscript $0$ an unsteered feature.
A prime on a feature denotes its updated value, and primed summation indices are distinct dummy indices.
\Cref{fig:overview} writes the features $x_{\ell a}$ of one module as $x_1,\dots,x_N$ over its $N$ positions.
The operators $\operatorname{sg}$, $\nabla$ and $\odot$ denote stop-gradient, differentiation and elementwise multiplication.
$[\,;\,]$ concatenates token sequences, and $\operatorname{clip}$ clamps to the stated interval.
$\|\cdot\|_1$ sums absolute values, $\|\cdot\|_2$ is the Euclidean norm, and $\top$ denotes transpose.
For a finite set, $|\mathcal S|$ counts its elements.

\noindent\textbf{Terms.}
The main paper uses the following terms.
A \emph{policy step} is one call of the policy: it encodes the current images and samples one \emph{action chunk}, the 16 joint-position targets at offsets $3,6,\dots,48$ recorded steps (\cref{tab:suppl_hyper}). GFLOPs and latency are reported per policy step.
\emph{Recorded steps} index the demonstrations, in which consecutive actions of a chunk are three recorded steps apart. In closed-loop rollouts, the robot step $t$ counts executed actions, which \cref{fig:qualitative} calls the recorded step index. A policy step executes one 16-action chunk, so $t=16$ and $t=32$ in the rollout figures start the second and third policy steps.
The \emph{predictor} consists of the WAM's two denoising networks: the \emph{video expert} predicts the future latent tokens and the \emph{action expert} predicts the action chunk.
The \emph{future-token budget} is the number of future visual tokens that the video expert predicts at each policy step, \eg, $2\times6\times5=60$ (\cref{tab:suppl_geometry}).
Of the $T_{\mathrm a}$ action denoising steps in a policy step, $T_{\mathrm v}$ are \emph{video refreshes}, which also denoise the future tokens and update the cached video features. The remaining \emph{action-only steps} run only the action expert on the cached features, and $[T_{\mathrm v},T_{\mathrm a}]$ is the \emph{denoising schedule}.
\emph{Future frames}, also called future observations, are the recorded frames at offsets $6,12,\dots,48$ after the current frame, and the video expert predicts them as future tokens. Inference never sees them. \emph{Imagined} frames are future frames predicted by the video expert and decoded by the frozen VAE.
A \emph{causal} video VAE encodes each frame from that frame and earlier ones only, so the first latent of a clip depends only on the current frame.
\emph{Valid} positions, cells and tokens contain image content of a camera view. Positions entirely in the black padding of the current composite (\cref{sec:suppl_steering}) are invalid.
\emph{Type embeddings} are learned vectors, one per context-token type, that let cross-attention distinguish instruction tokens from region tokens.
Attention masses are averaged over attention heads, which are unrelated to the head camera.
The \emph{relevance readout} turns the attention masses of the modules in $\mathcal M$ into $\hat p$ through the exponent $\nu$ and the camera-wise softmax. It acts before the gates, so it is trained even while $\psi_\ell=0$.
A \emph{micro-batch} is the four samples that one GPU processes in one forward and backward pass. The \emph{action-sensitivity cadence} is the computation of $p^{\mathrm{act}}$ on every fourth micro-batch.
The \emph{sample stream} is the ordered sequence of training samples, which matched models share.
A \emph{temporal window} is one training sample: a current frame with the recorded future frames and the action chunk of the next 48 recorded steps. It is \emph{valid} when these steps lie within the demonstration.
The \emph{unseen} instruction split evaluates with the benchmark's held-out instructions, and the \emph{step limit} is its per-task maximum episode length in executed actions.
\emph{GB10} is the NVIDIA GB10 superchip of a DGX Spark, used for the controlled benchmark, and A800 GPUs run the closed-loop evaluation.
\emph{Uniform mass} is $1/|\mathcal N_v|$, the probability that the uniform distribution assigns to each token of camera $v$ (\cref{fig:relevance_main,fig:relevance_maps}).
In \cref{tab:published}, \emph{same parameters} means the same EfficientWAM backbone, to which \ourmethod adds 5.6M steering parameters (\cref{tab:suppl_hyper}).

\subsection{Steering pass}
\label{sec:suppl_steering}

\Cref{alg:steering} gives the encoder pass, run once per action chunk, and the additional training steps.
Here $H$ is the working feature tensor, and $U_\ell$, $m_\ell$, $w_\ell$ and $\pi_\ell$ collect the updates $U_{\ell a}$, masses $m_{\ell a}$, steering weights $w_{\ell a}$ and region overlaps $\pi_{\ell ar}$ of \cref{sec:steering} on the grid of module $\ell$.

\begin{algorithm}[b]
\caption{\textbf{Steering for training and deployment.}}
\label{alg:steering}
\footnotesize
\begin{algorithmic}[1]
\Require observation $o_t$, instruction embedding $u$, robot state $q_t$
\State SLIC superpixels $R_v$, overlaps $\pi_{\ell ar}$, region/camera areas $n_{\ell r},N_{\ell v}$
\State $H\gets$ early frozen encoder layers on $o_t$, region appearance $f_r$
\State context $C_1=C\gets[\tilde u;\tilde r_1;\dots;\tilde r_{|R|}]$ of instruction, region tokens
\For{$\ell=1,\dots,L$}
  \State advance $H$ through the frozen blocks preceding $S_\ell$
  \State updates $U_\ell$, masses $m_\ell\gets$ cross-attention from $H$ to $C_\ell$
  \State weights $w_\ell\gets$ region allocation from $m_\ell$ and $\pi_{\ell}$ \Comment{\cref{eq:allocation_main}}
  \State rotate each feature of $H$ by $U_\ell$, gate $\psi_\ell$ and weights $w_\ell$ \Comment{\cref{eq:module}}
  \If{$\ell<L$}
    \State prompts $P_\ell\gets$ top-$k_{\mathrm p}$ features of $H$ by $m_\ell$, projected
    \State $C_{\ell+1}\gets[C;P_\ell]$
  \EndIf
\EndFor
\State $z\gets$ remaining frozen layers on $H$, followed by fixed patch packing
\State relevance $\hat p\gets$ readout from the masses $m_\ell$, $\ell\in\mathcal M$ \Comment{\cref{sec:steering}}
\State run the WAM conditioned on $(z,u,q_t)$: sample at deployment, predict flow velocities during training
\Statex \textit{Training only}
\State observed-change target $p^{\mathrm{chg}}\gets\Pi_\rho(b^{\mathrm{chg}})$ from $X$, $Z_F$ \Comment{\cref{eq:change,eq:target}}
\State every fourth micro-batch: action-sensitivity target $p^{\mathrm{act}}\gets\Pi_\rho(s)$ \Comment{\cref{eq:sensitivity}}
\State minimize $\mathcal L_{\mathrm{act}}+\lambda_{\mathrm f}\mathcal L_{\mathrm{fut}}+\lambda_{\mathrm r}\mathcal L_{\mathrm{rel}}$ \Comment{\cref{eq:objective}}
\end{algorithmic}
\end{algorithm}

\noindent\textbf{Regions.}
The current composite is one $384\times320$ image: the head view above the two wrist views, centered with black padding.
Camera-local SLIC (simple linear iterative clustering) superpixel segmentation~\cite{achanta2012slic} operates on a $96\times80$ area-downsampled copy of the composite, in CIELAB color with compactness 10 and at most five iterations, and produces at most ten regions for the head camera and three for each wrist camera, 16 region slots in total.
Unused slots are masked, and fractional overlap projects valid region geometry to the feature grid of each steering module.
Padding positions receive steering weight one and are excluded from region and relevance normalization.
Allocation denominators use positive numerical floors.

\noindent\textbf{Modules, prompts and relevance prediction.}
The five steering modules sit at five sites of the VAE encoder: sites 1--4 follow its four stages, and site 5 precedes its middle self-attention.
Three of the five steering modules operate on the $24\times20$ current latent grid and form the set $\mathcal M$ used for relevance prediction.
Their mean instruction-attention mass is raised to the positive learned exponent $\nu$ and summed over each $2\times2$ current token patch, which is equivalent to a log-sum-exp of the cell log-scores $\nu\log\bar m_c$.
Normalization then produces a distribution over the 80 head-camera tokens and over the 20 tokens of each wrist camera.
The visual prompts consist of the 16 valid features with highest instruction attention in the preceding module, projected to the common context width.
Every module retains the base context, and visual prompts remain inside the encoder.

\noindent\textbf{Gradient paths and numerical safeguards.}
The Wan2.2 VAE and T5 text encoders are frozen, while the steering modules, context connectors and, after the steering-only stage, the WAM's video and action experts are trainable.
Frozen layers on the steering path remain differentiable with respect to their inputs.
The relevance targets are detached, but attention remains differentiable through the relevance loss and, once the gates open, through the task losses.
If the change scores $b_i$ or sensitivity scores $s_i$ of a camera sum to zero, the target normalization $\Pi_\rho$ in \cref{eq:target} returns the uniform distribution over its tokens.
If the tangent direction $d_{\ell a}$ is zero, \cref{eq:module} leaves the input feature $x_{\ell a}$ unchanged.
Local norm restoration is applied at each steering site, not as a constraint on the final latent.
Numerical floors stabilize small denominators, and near-zero input features remain unchanged.
Projection and normalization use FP32 before casting back to the feature dtype, with norm preservation subject to numerical rounding.

\noindent\textbf{Rotation geometry.}
In \cref{eq:module}, the incoming feature $x=x_{\ell a}$ at position $a$ of module $\ell$ moves along the tangent direction $d_{\ell a}$ (the component of the cross-attention update $U_{\ell a}$ orthogonal to $x$), scaled by the bounded gate $\psi_\ell$ and steering weight $w_{\ell a}$.
For nonzero $x$ and $d_{\ell a}$, let $\vartheta_{\ell a}=\arctan(\psi_\ell w_{\ell a})$ be the signed rotation angle in their spanned plane. By orthogonality, \cref{eq:module} is equivalent to
\begin{equation}
 x'_{\ell a}=\cos(\vartheta_{\ell a})x+
 \sin(\vartheta_{\ell a})\|x\|_2\frac{d_{\ell a}}{\|d_{\ell a}\|_2},
 \label{eq:suppl_rotation}
\end{equation}
where $x'_{\ell a}$ is the norm-restored output.
Thus $\|x'_{\ell a}\|_2=\|x\|_2$, and because the gate stays below its bound, $|\psi_\ell|<\kappa$, and $w_{\ell a}\leq w_{\max}$, the angle satisfies $|\vartheta_{\ell a}|\leq\arctan(\kappa w_{\max})$ in exact arithmetic.
The plane and angle depend on the feature and context, so the module does not apply one shared orthogonal matrix to all positions.

\subsection{Current and future coordinate grids}
\label{sec:suppl_future}

\begin{table}[t]
    \centering
    \footnotesize
    \caption{\emph{Current and future token grids.}
    $X$: unsteered current latent for the observed-change target. Dimensions list time (if present), height and width. --: not packed.}
    \vspace{-3mm}
    \label{tab:suppl_geometry}
    \setlength{\tabcolsep}{2.2pt}
    \renewcommand{\arraystretch}{0.95}
    \begin{tabular}{l ccc r}
        \toprule
        & & & \multicolumn{2}{c}{\textcolor{perfseg}{\textbf{WAM tokens}}} \\
        \cmidrule(l){4-5}
        \textbf{Grid} & Input & Latent & Grid & Count \\
        \midrule
        \rowcolor{perffinetuned}
        \multicolumn{5}{l}{\textit{Current observation and target latents}} \\
        Current (steered) & $384\times320$ & $24\times20$ & $12\times10$ & 120 \\
        $X$, 24 tokens & $128\times96$ & $8\times6$ & -- & -- \\
        $X$, 60 tokens & $192\times160$ & $12\times10$ & -- & -- \\
        $X$, 112 tokens & $256\times224$ & $16\times14$ & -- & -- \\
        $X$, 240 tokens & $384\times320$ & $24\times20$ & -- & -- \\
        \rowcolor{perfgeneralist}
        \multicolumn{5}{l}{\textit{Future visual prediction}} \\
        Future, 24 tokens & $8\times128\times96$ & $2\times8\times6$ & $2\times4\times3$ & 24 \\
        Future, 60 tokens & $8\times192\times160$ & $2\times12\times10$ & $2\times6\times5$ & 60 \\
        Future, 112 tokens & $8\times256\times224$ & $2\times16\times14$ & $2\times8\times7$ & 112 \\
        Future, 240 tokens & $8\times384\times320$ & $2\times24\times20$ & $2\times12\times10$ & 240 \\
        \bottomrule
    \end{tabular}
    \vspace{-4mm}
\end{table}

\Cref{tab:suppl_geometry} lists the grids involved.
The VAE downsamples by 16 in space and 4 in time, with $D_E=48$ channels per latent cell. Packing $2\times2$ latent cells gives $D_z=192$ values per packed current token $z_i$ before projection.
Each current token covers a $32\times32$ area of the current composite.
Future frames serve only as training targets: they are resized by antialiased bilinear interpolation before frozen VAE encoding, and the resulting target latents are never pooled. Inference encodes only the current frame.
For the observed-change target at 60 future tokens, the current frame and eight future frames are encoded as one causal clip at $192\times160$ by the frozen, unsteered VAE.
The first latent depends only on the current frame and supplies the unsteered current latent $X$, and the two remaining temporal latents form the future latents $Z_F=(Z_{F,1},Z_{F,2})$, the same tensor that the future loss uses as its target.
A cell of their $12\times10$ grid covers the same image-coordinate area as one current token, although it need not contain the same object after motion.
Thus the area average $\mathcal A_i$ over the footprint of current token $i$ in \cref{eq:change} selects one target cell.
At 240 future tokens, the same nine-frame clip is encoded at the full $384\times320$ resolution: $X$ and $Z_F$ have a $24\times20$ grid, and $\mathcal A_i$ averages squared cell changes over the $2\times2$ cells of current token $i$.
At 24 and 112 future tokens, the clip is encoded at $128\times96$ and $256\times224$, and $\mathcal A_i$ weights the squared changes of the $8\times6$ and $16\times14$ cells by their exact overlap with current token $i$.
All variants compare fixed image coordinates without temporal correspondence between superpixels.
The WAM's video expert groups $2\times2$ cells into one token: each future latent has 30 tokens and 120 spatial loss locations at the 60-token resolution, or 120 tokens and 480 locations at full resolution.
In \ourmethod, relevance neither weights their loss nor reorders their noise or positional encoding.

\section{Training details}
\label{sec:suppl_training}

\begin{table}[t]
    \centering
    \footnotesize
    \caption{\emph{Training and model settings.}}
    \vspace{-3mm}
    \label{tab:suppl_hyper}
    \setlength{\tabcolsep}{4pt}
    \renewcommand{\arraystretch}{0.95}
    \begin{tabular}{@{}l@{\hspace{8pt}}l@{}}
        \toprule
        \textbf{Setting} & \textbf{Value} \\
        \midrule
        \rowcolor{perffinetuned}
        \multicolumn{2}{@{}l@{}}{\textit{Optimization}} \\
        Optimizer & AdamW, weight decay $1.0\times10^{-3}$, cosine decay \\
        Precision & BF16 compute, FP32 trainable weights \\
        Batch and updates & global batch 128 (32 GPUs $\times$ 4), 80,000 updates \\
        Base learning rates & $(5.0,1.0,10.0){\times}10^{-5}$ (action, video, steering) \\
        Steering-only stage & $T_{\mathrm s}=10{,}000$ updates \\
        Predictor & rate multiplier $\eta_{\mathrm W}=0.1$, warm-up 1,000 \\
        \rowcolor{perfgeneralist}
        \multicolumn{2}{@{}l@{}}{\textit{Steering}} \\
        Modules & $L=5$, relevance set $|\mathcal M|=3$ at $24\times20$ \\
        Regions & 16 slots: head 10, each wrist 3 \\
        Visual prompts & $k_{\mathrm p}=16$ \\
        Gate bound & $\kappa=0.1$ \\
        Steering weights & $[w_{\min},w_{\max}]=[0.5,2.0]$ \\
        Allocation & mixing $\beta=0.5$, IDF cap $c_{\mathrm{IDF}}=2.0$ \\
        Score floor & $\epsilon=1.0\times10^{-8}$ \\
        Added parameters & 5.6M \\
        \rowcolor{perffinetuned}
        \multicolumn{2}{@{}l@{}}{\textit{Objective}} \\
        Future loss & flow matching, weight $\lambda_{\mathrm f}=0.1$ \\
        Relevance & weight $\lambda_{\mathrm r}=5.0\times10^{-2}$, uniform mix $\rho=0.2$ \\
        Action sensitivity & every fourth micro-batch \\
        \rowcolor{perfgeneralist}
        \multicolumn{2}{@{}l@{}}{\textit{Prediction and inference}} \\
        Future & 8 frames at offsets $6,12,\dots,48$ \\
        Actions & 16 joint targets at offsets $3,6,\dots,48$ \\
        Video refreshes $T_{\mathrm v}$ & 2 (60 tokens), 10 (240 tokens) \\
        Action steps $T_{\mathrm a}$ & 10 denoising steps \\
        \bottomrule
    \end{tabular}
    \vspace{-4mm}
\end{table}

\noindent\textbf{Configuration.}
\Cref{tab:suppl_hyper} lists the training and model settings, with steering entries specific to \ourmethod.
Training starts from EfficientWAM~\cite{li2026efficientwam} and its action-normalization statistics.
For fair comparison, each fine-tuned baseline joins the same sample stream at update 10,000.
Both models receive 70,000 expert updates, while \ourmethod trains steering throughout all 80,000 updates.

\begin{table}[t]
    \centering
    \footnotesize
    \caption{\emph{Training cost} on 32 A800 GPUs.
    EfficientWAM is fine-tuned without steering. Memory: peak per GPU. Schedule: $[T_{\mathrm v},T_{\mathrm a}]$, video refreshes and action denoising steps.}
    \vspace{-3mm}
    \label{tab:suppl_cost}
    \setlength{\tabcolsep}{3.5pt}
    \renewcommand{\arraystretch}{0.95}
    \begin{tabular}{l rrrr}
        \toprule
        & \multicolumn{3}{c}{\textcolor{perfseg}{\textbf{Training schedule and time}}} & \textcolor{perfseg}{\textbf{Memory}} \\
        \cmidrule(lr){2-4} \cmidrule(l){5-5}
        \textbf{Model} & Updates & s/update & Wall-clock & (GiB) \\
        \midrule
        \rowcolor{perffinetuned}
        \multicolumn{5}{l}{\textit{60 future tokens, schedule $[2,10]$}} \\
        EfficientWAM & 70,000 & 0.553 & 10.7\,h & 24.3 \\
        \quad + \textbf{\ourlabel} & 80,000 & 0.905 & 20.1\,h & 24.4 \\
        \rowcolor{perfgeneralist}
        \multicolumn{5}{l}{\textit{240 future tokens, schedule $[10,10]$}} \\
        EfficientWAM & 70,000 & 0.756 & 14.7\,h & 24.3 \\
        \quad + \textbf{\ourlabel} & 80,000 & 1.092 & 24.3\,h & 24.7 \\
        \bottomrule
    \end{tabular}
    \vspace{-4mm}
\end{table}

\noindent\textbf{Training cost.}
\Cref{tab:suppl_cost} reports the cost of \ourmethod and its fine-tuned baselines.
Steering adds 0.35\,s/update at 60 tokens and 0.34\,s at 240, with nearly unchanged memory.

\noindent\textbf{Compared configurations.}
\Cref{tab:components} compares four steered configurations with the same initialization, sample stream, and training schedule.
The weighted-loss variant (wL) extends \ourmethod with relevance-weighted future flow-matching loss, while the other three variants each ablate a single component from wL: loss weighting (recovering \ourmethod), relevance supervision, or visual prompts.
Consequently, wL serves as a matched reference to isolate each component's effect.
In wL, each future cell's loss weight is computed from the detached relevance $\hat p$ of its spatially corresponding current-frame token, capped at $4\times$ the uniform weight, normalized to unit mean, and averaged with a uniform weight of $1$.
Ablating this weighting assigns equal weight to every future cell, as in \ourmethod.
\ourmethod achieves the highest mean success overall, outperforming wL by 0.4 percentage points, a margin within one standard error (\cref{tab:suppl_stats}).
Given no clear gain from relevance weighting, we adopt the simpler unweighted formulation (\cref{sec:suppl_analyses}).

\noindent\textbf{Scope of component attribution.}
Relevance supervision trains the attention masses of the modules in $\mathcal M$ from the first update, while zero-initialized gates still block task-loss gradients. Removing it therefore alters both the spatial training signal and early optimization dynamics. Moreover, because relevance supervision jointly optimizes two targets ($p^{\mathrm{chg}}$ and $p^{\mathrm{act}}$), ablating it removes both simultaneously and leaves their individual contributions unresolved. In \Cref{sec:suppl_controls}, we include an unsupervised control built directly on \ourmethod. \Cref{sec:suppl_controls} further compares a conventional instruction-conditioned adapter (matched in encoder sites, conditioning inputs, steering-only stage, and predictor updates) and a gated-residual variant of \ourmethod, and tests \ourmethod under a steering-only instruction swap.

\section{Evaluation protocol and statistics}
\label{sec:suppl_protocol}

\noindent\textbf{Episodes.}
Each of the 50 tasks is evaluated in both \texttt{demo\_clean} and \texttt{demo\_randomized}, using the benchmark's \texttt{unseen} instruction split and task-specific success checker and step limit.
The official configurations disable these randomizations in clean scenes and enable them in randomized scenes: background, clutter, lighting and table height.
The evaluator advances through candidate scenes, rejecting those that fail its scene-validity checks (scene setup and a successful run of the benchmark's scripted expert), until 100 policy episodes have been evaluated.
Ablations use the same count, compared with 20 episodes per task in the ablations of EfficientWAM~\cite{li2026efficientwam}.
Policy failures on accepted scenes count in the denominator, whereas scene rejection occurs before policy evaluation.
Scene rejection can produce different episode sets across models, so we apply no episode-level paired tests.

\noindent\textbf{Success and aggregation.}
Let $y_{\tau,\sigma,e}\in\{0,1\}$ denote the benchmark success outcome for task $\tau$, setting $\sigma$ and evaluated episode $e$.
We report success percentages
\begin{equation*}
\begin{aligned}
\mathrm{SR}_\sigma&=\frac{100}{50\cdot100}\sum_{\tau=1}^{50}\sum_{e=1}^{100}y_{\tau,\sigma,e},\\
\mathrm{Mean}&=\frac{\mathrm{SR}_{\mathrm{clean}}+\mathrm{SR}_{\mathrm{randomized}}}{2}.
\end{aligned}
\end{equation*}
Each setting therefore weights every task equally, and Mean weights the two settings equally.
Tables abbreviate randomized as Rand. and write the denoising schedule as $[T_{\mathrm v},T_{\mathrm a}]$: video refreshes and action denoising steps.
A complete suite covers all 100 task--setting pairs with 100 episodes each, and every reported suite uses one method, episode procedure, denoising schedule and future-token budget.
All success differences use percentage-point units.

\noindent\textbf{Reproducing EfficientWAM.}
Released EfficientWAM reaches 81.8\% clean and 77.8\% randomized success with 60 future tokens and 84.2\% and 84.2\% with 240, below the published 83.1\% and 82.0\% and 86.7\% and 85.7\%~\cite{li2026efficientwam}.
The gap remains unexplained, so our comparisons use one evaluation protocol for every EfficientWAM variant.

\noindent\textbf{Official evaluation code.}
To check our evaluation path, we ran the authors' released EfficientWAM code with their 240-token configuration, ten video refreshes and full-resolution futures, on two clean tasks with unseen instructions and 100 episodes each.
It succeeds in 92 and 68 episodes on \texttt{adjust\_bottle} and \texttt{move\_stapler\_pad}, compared with 93 and 69 in our evaluation.
This checks agreement on two tasks only. Simulator and library versions are possible explanations for the published-rate gap, but these checks do not isolate its cause.

\noindent\textbf{Evaluation hardware.}
All main-comparison suites run on NVIDIA A800 GPUs, including EfficientWAM at both budgets.
A complete suite takes 110--116 GPU-hours, with most time spent in single-threaded physics simulation.

\noindent\textbf{Future-token counts of published baselines.}
Fast-WAM uses no future tokens because it removes future generation at inference~\cite{yuan2026fastwam}.
Motus's released RoboTwin configuration gives 240 future tokens~\cite{bi2025motus}.
UWM's released setup uses two $224{\times}224$ frames per camera and an SDXL VAE with $2{\times}4{\times}4$ latent patches~\cite{zhu2025uwm}.
Each of the three views yields 49 next-observation tokens, giving 147 in total.

\subsection{Statistics}
\label{sec:suppl_analyses}

\noindent\textbf{Scope and configuration selection.}
All models are evaluated at the end of training.
Our final configuration was selected at 60 future tokens among four steered variants sharing identical initialization, sample stream, and training schedule: wL, wL without relevance supervision, wL without visual prompts, and \ourmethod (\cref{tab:components}).
Because RoboTwin~2.0 provides no separate validation split, this selection, along with earlier development rounds exploring alternative steering objectives, was performed on the full benchmark suites reported here.
Once chosen, the recipe was frozen and used to train the matched pairs at 24, 112, and 240 future tokens without further selection.
The matched pairs at 24, 60, 112, and 240 future tokens constitute four independently trained comparisons, and in each \ourmethod exceeds its fine-tuned baseline by more than twice the approximate episode standard error of 0.5--0.6 points (\cref{tab:robotwin2_results}).
Neither these error estimates nor the task-level sign tests below account for configuration selection.

\noindent\textbf{Episode noise.}
Let $p_{\mathrm A,\sigma}$ and $p_{\mathrm B,\sigma}$ be the empirical success proportions of models A and B over $n=5000$ episodes in setting $\sigma\in\{\mathrm{clean},\mathrm{randomized}\}$.
The approximate standard error of their mean-success difference is
\begin{equation*}
\mathrm{SE}=\tfrac12\Bigl(\textstyle\sum_{\sigma}\bigl[p_{\mathrm A,\sigma}(1-p_{\mathrm A,\sigma})+p_{\mathrm B,\sigma}(1-p_{\mathrm B,\sigma})\bigr]/n\Bigr)^{1/2}.
\end{equation*}
SE denotes standard error in proportion units, and multiplying by 100 gives percentage points. This pooled binomial approximation treats episodes as independent and ignores task-dependent success probabilities and cross-model covariance. It describes episode sampling only.

\noindent\textbf{Sign test.}
We count the task--setting pairs in which one model succeeds more often than the other, drop ties, and apply an exact two-sided binomial test with probability one half.
The reference binomial distribution assumes independent, exchangeable signs under the null. Pooling settings can violate independence because each task occurs twice. The reported $p$-values are therefore exploratory, unadjusted for multiple comparisons or configuration selection, and are not confirmatory evidence of a method effect.

\begin{table*}[t]
    \centering
    \footnotesize
    \caption{\emph{Success differences and uncertainty} (points).
    Purple: \ourmethod minus unsteered EfficientWAM at the same budget and schedule.
    SE: standard error. $\pm$: task wins/losses. $p$: exploratory pooled sign test. wL: \ourmethod with relevance-weighted future loss. w/o sup./prompts: without relevance supervision/visual prompts. $[T_{\mathrm v},T_{\mathrm a}]$: video refreshes and action denoising steps.}
    \vspace{-3mm}
    \label{tab:suppl_stats}
    \setlength{\tabcolsep}{7pt}
    \renewcommand{\arraystretch}{0.95}
    \begin{tabular}{l rrr r cc r}
\toprule
& \multicolumn{4}{c}{\textcolor{perfseg}{\textbf{Difference and SE (points)}}} & \multicolumn{3}{c}{\textcolor{perfseg}{\textbf{Task-level sign test}}} \\
\cmidrule(lr){2-5} \cmidrule(l){6-8}
\textbf{Comparison} & Clean & Rand. & Mean & SE & $\pm$ clean & $\pm$ rand. & $p$ \\
\midrule
\rowcolor{perffinetuned}
\multicolumn{8}{l}{\textit{60 future tokens}} \\
\textbf{\ourlabel} $-$ EfficientWAM (fine-tuned) & \gaincell{+0.7} & \gaincell{+1.8} & \gaincell{+1.3} & 0.5 & 24/13 & 27/10 & $1.5\times10^{-3}$ \\
\textbf{\ourlabel} $-$ EfficientWAM (released) & \gaincell{+1.7} & \gaincell{+2.8} & \gaincell{+2.2} & 0.6 & 27/11 & 34/8 & $<1.0\times10^{-3}$ \\
EfficientWAM (fine-tuned) $-$ EfficientWAM (released) & $+1.0$ & $+1.0$ & $+1.0$ & 0.6 & 22/18 & 25/17 & $2.2\times10^{-1}$ \\
\textbf{\ourlabel} $-$ wL w/o sup. & $+1.0$ & $+0.8$ & $+0.9$ & 0.5 & 26/11 & 25/16 & $8.8\times10^{-3}$ \\
wL w/o sup. $-$ EfficientWAM (fine-tuned) & $-0.3$ & $+1.0$ & $+0.4$ & 0.6 & 19/19 & 21/18 & $8.2\times10^{-1}$ \\
wL $-$ wL w/o sup. & $+0.7$ & $+0.4$ & $+0.5$ & 0.6 & 23/18 & 26/16 & $1.2\times10^{-1}$ \\
wL $-$ wL w/o prompts & $-0.4$ & $+0.7$ & $+0.1$ & 0.5 & 20/21 & 24/13 & $3.1\times10^{-1}$ \\
\textbf{\ourlabel} $-$ wL & $+0.3$ & $+0.4$ & $+0.4$ & 0.5 & 23/15 & 21/18 & $2.5\times10^{-1}$ \\
\rowcolor{perffinetuned}
\multicolumn{8}{l}{\textit{Released configurations}} \\
EfficientWAM (240 tokens) $-$ EfficientWAM (60 tokens) & $+2.4$ & $+6.4$ & $+4.4$ & 0.5 & 26/20 & 35/10 & $1.5\times10^{-3}$ \\
\textbf{\ourlabel} (60 tokens) $-$ EfficientWAM (240 tokens) & $-0.7$ & $-3.6$ & $-2.2$ & 0.5 & 23/21 & 13/30 & $1.3\times10^{-1}$ \\
\rowcolor{perfgeneralist}
\multicolumn{8}{l}{\textit{Reduced schedules (60 future tokens)}} \\
\textbf{\ourlabel} $-$ EfficientWAM (fine-tuned) at $[1,10]$ & \gaincell{+1.3} & \gaincell{+0.2} & \gaincell{+0.7} & 0.6 & 22/18 & 18/19 & $8.2\times10^{-1}$ \\
\textbf{\ourlabel} $-$ EfficientWAM (fine-tuned) at $[2,5]$ & \gaincell{+0.8} & \gaincell{+1.5} & \gaincell{+1.1} & 0.6 & 21/22 & 27/13 & $1.9\times10^{-1}$ \\
\textbf{\ourlabel}: $[1,10]-[2,10]$ & $-1.3$ & $-2.2$ & $-1.8$ & 0.6 & 12/28 & 14/30 & $<1.0\times10^{-3}$ \\
\textbf{\ourlabel}: $[2,5]-[2,10]$ & $-0.2$ & $-0.6$ & $-0.4$ & 0.5 & 15/19 & 17/24 & $2.5\times10^{-1}$ \\
EfficientWAM (fine-tuned): $[1,10]-[2,10]$ & $-1.9$ & $-0.6$ & $-1.3$ & 0.6 & 13/24 & 20/21 & $2.1\times10^{-1}$ \\
EfficientWAM (fine-tuned): $[2,5]-[2,10]$ & $-0.3$ & $-0.3$ & $-0.3$ & 0.6 & 20/21 & 18/22 & $6.6\times10^{-1}$ \\
\bottomrule
\end{tabular}

    \vspace{-2mm}
\end{table*}

\noindent\textbf{All comparisons.}
\Cref{tab:suppl_stats} applies these measures to the model, schedule and single-component ablation comparisons.
Under the reduced schedules $[1,10]$ and $[2,5]$, \ourmethod still exceeds its fine-tuned baseline in mean success, with exploratory pooled $p\ge1.8\times10^{-1}$. These values should not be treated as pass/fail decisions.
For \ourmethod versus fine-tuned EfficientWAM at 60 tokens, the sign tests give randomized $p=7.6\times10^{-3}$ and clean $p=9.9\times10^{-2}$.

\section{Additional results}
\label{sec:suppl_results}
\Cref{tab:robotwin2_results} groups EfficientWAM and the matched fine-tuning comparisons by future-token budget.
All models use the 1.0B-parameter EfficientWAM backbone and our complete-suite protocol: 50 tasks, two settings and 100 episodes per task and setting.
Fine-tuned EfficientWAM matches \ourmethod in initialization, data, denoising schedule and expert updates, and both models are trained at each budget, including 24 and 112 tokens.
The 60- and 240-token rows repeat \cref{tab:published}. At 240 tokens, both models start from EfficientWAM with 240 tokens and use schedule $[10,10]$.
\begin{table}[t]
    \centering
    \footnotesize
\caption{\emph{Matched success and computation by future-token budget} (success, \%).
GFLOPs and mean latency (ms, A800): per policy step. + \ourmethod: trained with \ourmethod steering. \gaincell{\Delta}: mean-success gain over fine-tuned EfficientWAM. Bold: best per budget.}
    \vspace{-3mm}
    \label{tab:robotwin2_results}
    \tabcolsep 3pt
    \renewcommand{\arraystretch}{.95}
    \begin{tabular}{lrrcccr}
        \toprule
        \textbf{Model} & GFLOPs & ms & Clean & Rand. & Mean & \gaincell{\Delta} \\
        \midrule
        \rowcolor{perffinetuned}
        \multicolumn{7}{l}{\textit{240 future tokens, schedule $[10,10]$}} \\
        EfficientWAM~\cite{li2026efficientwam} & 7407.0 & 498.9 & 84.2 & 84.2 & 84.2 & \\
        \shortstack[l]{EfficientWAM\\(fine-tuned)} & 7407.0 & 498.8 & 83.5 & 83.9 & 83.7 & \\
        \rowcolor{rarerow}
        \quad + \textbf{\ourlabel} & 7412.8 & 522.9 & \perfbestcell{84.7} & \perfbestcell{85.2} & \perfbestcell{85.0} & \gaincell{+1.3} \\
        \rowcolor{perffinetuned}
        \multicolumn{7}{l}{\textit{112 future tokens, schedule $[2,10]$}} \\
        \shortstack[l]{EfficientWAM\\(fine-tuned)} & 1677.0 & 241.4 & 83.4 & 81.6 & 82.5 & \\
        \rowcolor{rarerow}
        \quad + \textbf{\ourlabel} & 1682.8 & 264.6 & \perfbestcell{84.1} & \perfbestcell{84.1} & \perfbestcell{84.1} & \gaincell{+1.6} \\
        \rowcolor{perffinetuned}
        \multicolumn{7}{l}{\textit{60 future tokens, schedule $[2,10]$}} \\
        EfficientWAM~\cite{li2026efficientwam} & 1492.0 & 241.2 & 81.8 & 77.8 & 79.8 & \\
        \shortstack[l]{EfficientWAM\\(fine-tuned)} & 1492.0 & 240.5 & 82.7 & 78.8 & 80.8 & \\
        \rowcolor{rarerow}
        \quad + \textbf{\ourlabel} & 1497.8 & 264.1 & \perfbestcell{83.5} & \perfbestcell{80.5} & \perfbestcell{82.0} & \gaincell{+1.3} \\
        \rowcolor{perffinetuned}
        \multicolumn{7}{l}{\textit{24 future tokens, schedule $[2,10]$}} \\
        \shortstack[l]{EfficientWAM\\(fine-tuned)} & 1365.0 & 239.9 & 77.3 & 75.7 & 76.5 & \\
        \rowcolor{rarerow}
        \quad + \textbf{\ourlabel} & 1370.8 & 263.0 & \perfbestcell{81.9} & \perfbestcell{79.7} & \perfbestcell{80.8} & \gaincell{+4.3} \\
        \bottomrule
    \end{tabular}
\end{table}

\noindent\textbf{Latency.}
Fewer future tokens barely shorten a policy step: fine-tuned EfficientWAM takes 239.9\,ms at 24 tokens and 240.5\,ms at 60 (\cref{tab:robotwin2_results}), whereas steering adds 23.1--24.1\,ms at every budget, 9.8\% of a policy step at 60 tokens and 4.8\% at 240.
\ourmethod at 24 tokens therefore matches the success of fine-tuned EfficientWAM at 60 tokens with 8.1\% fewer GFLOPs but 22.5\,ms more latency.
On the GB10 (\cref{tab:efficiency}), CPU superpixels and context construction take 8.5 of the 16.5\,ms that steering adds.

\noindent\textbf{Steering and continued adaptation.}
At 60 future tokens, fine-tuning EfficientWAM without steering improves upon the released model by 1.0 point, and \ourmethod adds another 1.3 points.
This decomposition is descriptive, however, because fine-tuning also alters the future-loss coefficient relative to the released model.
At 240 future tokens, the fine-tuned baseline falls 0.5 points below the released EfficientWAM, whereas \ourmethod exceeds EfficientWAM by approximately 0.8 points.
Thus \ourmethod achieves a matched gain of about 1.3 points over the fine-tuned baseline at both budgets.

\begin{table}[t]
    \centering
    \footnotesize
    \newcommand{\bestsuite}[1]{\cellcolor{rarerow}\textbf{#1}}
    \caption{\emph{Complete evaluation suites} (success, \%).
    ms: mean policy-step latency on A800. Unmarked EfficientWAM rows are not fine-tuned. Bold/italic: best/second-best per group.}
    \vspace{-3mm}
    \label{tab:suppl_suites}
    \setlength{\tabcolsep}{3.0pt}
    \renewcommand{\arraystretch}{0.95}
    \begin{tabular}{lc ccc r}
\toprule
& & \multicolumn{3}{c}{\textcolor{perfseg}{\textbf{Success (\%)}}} & \textcolor{perfseg}{\textbf{Latency}} \\
\cmidrule(lr){3-5} \cmidrule(l){6-6}
\textbf{Model} & $[T_{\mathrm v},T_{\mathrm a}]$ & Clean & Rand. & Mean & (ms) \\
\midrule
\rowcolor{perffinetuned}
\multicolumn{6}{l}{\textit{60 future tokens, default schedule $[2,10]$}} \\
EfficientWAM & \multirow{6}{*}{$[2,10]$} & 81.8 & 77.8 & 79.8 & 241.2 \\
\quad fine-tuned &  & 82.7 & 78.8 & 80.8 & 240.5 \\
wL &  & 83.2 & \perfsecondcell{80.1} & \perfsecondcell{81.7} & 265.0 \\
\quad w/o supervision &  & 82.5 & 79.8 & 81.1 & 263.1 \\
\quad w/o prompts &  & \perfbestcell{83.6} & 79.5 & 81.5 & 262.2 \\
\textbf{\ourlabel} &  & \perfsecondcell{83.5} & \bestsuite{80.5} & \bestsuite{82.0} & 264.1 \\
\rowcolor{perfgeneralist}
\multicolumn{6}{l}{\textit{60 future tokens, reduced schedules (evaluation only)}} \\
EfficientWAM (fine-tuned) & \multirow{2}{*}{$[1,10]$} & \perfsecondcell{80.9} & \perfsecondcell{78.1} & \perfsecondcell{79.5} & 199.8 \\
\quad + \textbf{\ourlabel} &  & \bestsuite{82.2} & \bestsuite{78.3} & \bestsuite{80.2} & 222.3 \\
\cmidrule(lr){1-6}
EfficientWAM (fine-tuned) & \multirow{2}{*}{$[2,5]$} & \perfsecondcell{82.5} & \perfsecondcell{78.4} & \perfsecondcell{80.5} & 172.8 \\
\quad + \textbf{\ourlabel} &  & \bestsuite{83.2} & \bestsuite{79.9} & \bestsuite{81.6} & 195.6 \\
\rowcolor{perffinetuned}
\multicolumn{6}{l}{\textit{240 future tokens, schedule $[10,10]$}} \\
EfficientWAM & \multirow{3}{*}{$[10,10]$} & \perfsecondcell{84.2} & \perfsecondcell{84.2} & \perfsecondcell{84.2} & 498.9 \\
\quad fine-tuned &  & 83.5 & 83.9 & 83.7 & 498.8 \\
\quad + \textbf{\ourlabel} &  & \bestsuite{84.7} & \bestsuite{85.2} & \bestsuite{85.0} & 522.9 \\
\bottomrule
\end{tabular}

    \vspace{-4mm}
\end{table}

\noindent\textbf{Success by setting.}
\Cref{tab:suppl_suites} lists the success in each setting and the policy-step time of the complete 60- and 240-token suites.
At 60 future tokens, the gain of \ourmethod over its fine-tuned baseline is larger in randomized than in clean scenes: 1.8 against 0.7 points. At 240 tokens, the gains are similar across settings: 1.3 points in randomized and 1.2 in clean scenes.
Halving action denoising steps costs each method at most 0.6 points per setting.
Halving video refreshes costs 2.2 points for \ourmethod in randomized scenes and 1.9 for fine-tuned EfficientWAM in clean scenes.

\noindent\textbf{One model for several budgets.}
\Cref{tab:suppl_mixed} compares two ways to obtain a model for each future-token budget.
\emph{Trained at 60} evaluates the 60-token models at other budgets by mapping the rotary positions of $N_{\mathrm F}$ future tokens onto the trained $6\times5$ grid and adding $\log(60/N_{\mathrm F})$ to the attention logits of the future-token keys.
\emph{Per budget} trains a separate model at each budget, as in \cref{tab:robotwin2_results}, so at 60 tokens both groups contain the same models.
As in the original EfficientWAM, the per-budget models at 240 tokens start from its 240-token model with $[10,10]$, and all other models from its 60-token model with $[2,10]$.
Without retraining, success collapses at 24 tokens and drops by about 6 points at 112 tokens.
\ourmethod improves over fine-tuned EfficientWAM in every entry, by 0.9--4.3 points.
\begin{table}[t]
    \centering
    \footnotesize
    \caption{\emph{Two ways to serve several future-token budgets} (mean success, \%).
    FT: fine-tuned EfficientWAM. \gaincell{\Delta}: \ourmethod{} $-$ FT.}
    \vspace{-3mm}
    \label{tab:suppl_mixed}
    \setlength{\tabcolsep}{7pt}
    \renewcommand{\arraystretch}{0.95}
    \begin{tabular}{rrrrrrr}
        \toprule
        & \multicolumn{3}{c}{\textbf{Trained at 60}} & \multicolumn{3}{c}{\textbf{Per budget}} \\
        \cmidrule(lr){2-4} \cmidrule(lr){5-7}
        Tokens & FT & \ourmethod & \gaincell{\Delta} & FT & \ourmethod & \gaincell{\Delta} \\
        \midrule
        24 & 26.2 & 27.2 & \gaincell{+0.9} & 76.5 & 80.8 & \gaincell{+4.3} \\
        60 & 80.8 & 82.0 & \gaincell{+1.3} & 80.8 & 82.0 & \gaincell{+1.3} \\
        112 & 74.3 & 75.6 & \gaincell{+1.3} & 82.5 & 84.1 & \gaincell{+1.6} \\
        240 & 78.0 & 79.8 & \gaincell{+1.8} & 83.7 & 85.0 & \gaincell{+1.3} \\
        \bottomrule
    \end{tabular}
\end{table}

\subsection{Task-level patterns}
\label{sec:suppl_patterns}

\begin{figure}[t]
\centering
\includegraphics[width=\linewidth]{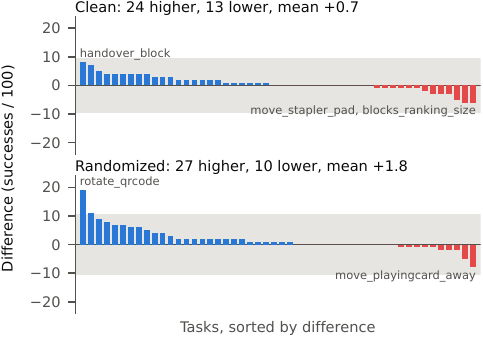}
\vspace{-6mm}
\caption{\emph{Per-task gains at 60 future tokens} (successes out of 100).
\ourmethod{} $-$ fine-tuned EfficientWAM, sorted per setting. Gray band: twice the median binomial standard error.}
\label{fig:per_task_gain}
\end{figure}

\Cref{fig:per_task_gain} reports all 50 per-task changes at 60 future tokens.
The largest randomized gains occur on \texttt{rotate\_qrcode} ($+19$), \texttt{handover\_block} ($+11$), and \texttt{place\_bread\_basket} ($+9$), whereas the largest drop occurs on \texttt{move\_playingcard\_away} ($-8$).
Because twice the binomial standard error of a single-task difference is about 10 points, these post-hoc extremes are diagnostic cases for inspection, not reliable task-specific effects.

\noindent\textbf{Per-task results.}
\label{sec:suppl_per_task}
\Cref{tab:per_task} lists the successes of every row in each task and setting with 60 future tokens.
With 100 episodes, the binomial standard error of a single task rate is up to five points, 
so these differences should be judged in aggregate rather than task by task.

\section{Steering design controls}
\label{sec:suppl_controls}
\begingroup
\begin{table}[t]
    \centering
    \footnotesize
    \caption{\emph{Steering design controls at 60 future tokens} (success, \%).
    $\Delta$: mean-success difference from \ourmethod{} (SE 0.55).}
    \label{tab:suppl_controls}
    \vspace{-3mm}
    \setlength{\tabcolsep}{4pt}
    \renewcommand{\arraystretch}{0.95}
    \begin{tabular}{l cccc}
        \toprule
        \textbf{Model} & Clean & Rand. & Mean & $\Delta$ \\
        \midrule
        EfficientWAM (fine-tuned) & 82.7 & 78.8 & 80.8 & $-1.3$ \\
        \rowcolor{rarerow}
        \textbf{\ourlabel} & 83.5 & 80.5 & 82.0 & -- \\
        \rowcolor{perffinetuned}
        \multicolumn{5}{l}{\textit{Trained controls}} \\
        Conventional adapter & 83.0 & 79.0 & 81.0 & $-1.0$ \\
        \ourmethod w/o supervision & 83.1 & 78.9 & 81.0 & $-1.0$ \\
        \ourmethod w/ gated residual & 83.4 & 79.8 & 81.6 & $-0.4$ \\
        \rowcolor{perfgeneralist}
        \multicolumn{5}{l}{\textit{Inference-time intervention on \ourmethod}} \\
        Instruction swap & 83.4 & 79.9 & 81.7 & $-0.3$ \\
        \bottomrule
    \end{tabular}
    \vspace{-2mm}
\end{table}
This section isolates individual components of the steering design at 60 future tokens under the default schedule $[T_{\mathrm v},T_{\mathrm a}]=[2,10]$ (\cref{tab:suppl_controls}).

\noindent\textbf{Trained controls.}
Each control is trained once from the released EfficientWAM checkpoint with the same sample stream, steering-only stage, and predictor updates as \ourmethod.
The conventional adapter replaces the bounded rotation with a gated residual cross-attention update,
\begin{equation*}
x'_{\ell a}=x_{\ell a}+\tanh(\gamma_\ell)\,\mathrm{RMS}(x_{\ell a})\,W^{o}_{\ell}\,\mathrm{attn}(x_{\ell a},C),
\end{equation*}
where $\mathrm{attn}(x_{\ell a},C)$ is multi-head cross-attention from the incoming feature $x_{\ell a}$ to the same instruction and region context $C$, $W^{o}_{\ell}$ is its output projection, $\mathrm{RMS}(x_{\ell a})$ is the root-mean-square of the feature's channels and $\gamma_\ell$ is a zero-initialized gate parameter.
It uses the same five encoder sites and follows gated cross-attention in frozen encoders~\cite{ruthardt2026steervit}.
It has no steering weights $w_{\ell a}$, visual prompts or relevance readout, and trains with the action and future losses only.
It has 5.2M trainable parameters and uses the same optimizer, learning rates and 256-dimensional context connectors.
\ourmethod w/o supervision removes both relevance targets, $p^{\mathrm{chg}}$ and $p^{\mathrm{act}}$, from \ourmethod itself and, unlike wL w/o supervision in \cref{tab:components}, keeps the unweighted future loss.
\ourmethod w/ gated residual keeps the steering weights, visual prompts, relevance supervision and unweighted future loss of \ourmethod, but replaces the bounded rotation of \cref{eq:module} with the gated residual update
$x'_{\ell a}=x_{\ell a}+\tanh(\gamma_\ell)\,w_{\ell a}\,\mathrm{RMS}(x_{\ell a})\,U_{\ell a},$
where $U_{\ell a}$ is the cross-attention update from which \cref{eq:module} takes its tangent direction $d_{\ell a}$.
This update changes the feature norm, and its gate $\tanh(\gamma_\ell)$ replaces the bounded gate $\psi_\ell$.
It has the same 5.6M trainable parameters as \ourmethod.

\noindent\textbf{Inference-time intervention.}
Unlike the trained controls, instruction swap modifies the evaluated \ourmethod model without retraining.
Its steering modules receive the RoboTwin task description of another task, the one 25 places later in the alphabetically sorted list of the 50 tasks, counting cyclically, while the WAM keeps the episode's instruction.

\noindent\textbf{Results.}
\ourmethod is the best configuration in \cref{tab:suppl_controls}: every control lowers mean success, by 0.3--1.0 points, and does so in both settings.
Without relevance supervision, \ourmethod falls back to 81.0, in line with \cref{tab:components}, so most of the gain depends on supervision.
The conventional adapter, which also lacks steering weights and prompts, gains only 0.3 points over fine-tuned EfficientWAM against 1.3 for \ourmethod, so cross-attention alone does not give the gain.
The other two changes cost less, mostly in randomized scenes: replacing the bounded rotation with a gated residual update loses 0.4 points and norm preservation, and swapping the steering instruction costs 0.3 points but keeps most of the gain.
\endgroup

\section{Training diagnostics of encoder steering}
\label{sec:suppl_diagnostics}

\begin{figure*}[t]
\centering
\includegraphics[width=\textwidth]{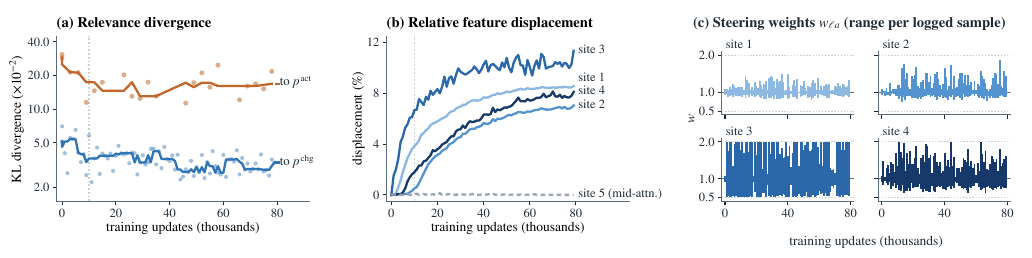}
\vspace{-8mm}
\caption{\emph{Training dynamics of \ourmethod.}
(a) Relevance divergence (KL) to $p^{\mathrm{chg}}$ and $p^{\mathrm{act}}$, (b) relative feature displacement and (c) steering-weight ranges at sites 1--4.
Dotted lines: weight bounds and end of the steering-only stage.}
\label{fig:training_dynamics}
\end{figure*}

\begin{table}[ht]
    \centering
    \footnotesize
    \caption{\emph{Early gradient norms and relevance KL} at update 1.
    Steering gates: $\gamma_\ell$. Steering modules: their other parameters.}
    \vspace{-3mm}
    \label{tab:suppl_gradients}
    \setlength{\tabcolsep}{5pt}
    \renewcommand{\arraystretch}{0.95}
    \begin{tabular}{l cc}
        \toprule
        & \multicolumn{2}{c}{\textcolor{perfseg}{\textbf{Variant}}} \\
        \cmidrule(l){2-3}
        \textbf{Parameter group / diagnostic} & \textbf{\ourcell} & \shortstack{wL w/o\\supervision} \\
        \midrule
        \rowcolor{perffinetuned}
        \multicolumn{3}{l}{\textit{Parameter-group gradient norms}} \\
        Steering modules & \textbf{$3.9\times10^{-3}$} & $1.9\times10^{-5}$ \\
        Steering gates & $4.6\times10^{-3}$ & $5.0\times10^{-3}$ \\
        Instruction connector $\phi_{\mathrm{text}}$ & \textbf{$1.1\times10^{-3}$} & $8.9\times10^{-6}$ \\
        Appearance connector $\phi_{\mathrm{rgb}}$ & \textbf{$5.0\times10^{-4}$} & $2.0\times10^{-6}$ \\
        Geometry connector $\phi_{\mathrm{geom}}$ & \textbf{$7.2\times10^{-4}$} & $1.8\times10^{-6}$ \\
        \rowcolor{perfgeneralist}
        \multicolumn{3}{l}{\textit{Relevance divergence}} \\
        Relevance KL to $p^{\mathrm{chg}}$ & $5.1\times10^{-2}$ & $5.1\times10^{-2}$ \\
        \bottomrule
    \end{tabular}
\end{table}

\noindent\textbf{Early gradient paths.}
At exactly zero gates, task losses cannot train the steering attention through the gated update, whereas the relevance loss can train the attention masses of the modules in $\mathcal M$.
\Cref{tab:suppl_gradients} reports update 1, after the initial gate update, rather than a measurement at exactly zero gates.
The wL ablation without relevance supervision logs the relevance KL but does not optimize it.
The supervised variant has much larger attention and connector gradients at this early point.
The unsupervised variant's small nonzero gradients are compatible with gates having opened, while detached future-loss weights do not themselves create a gradient path to attention.
These diagnostics do not establish the source of the success gain.

\begin{figure}[t]
\centering
\input{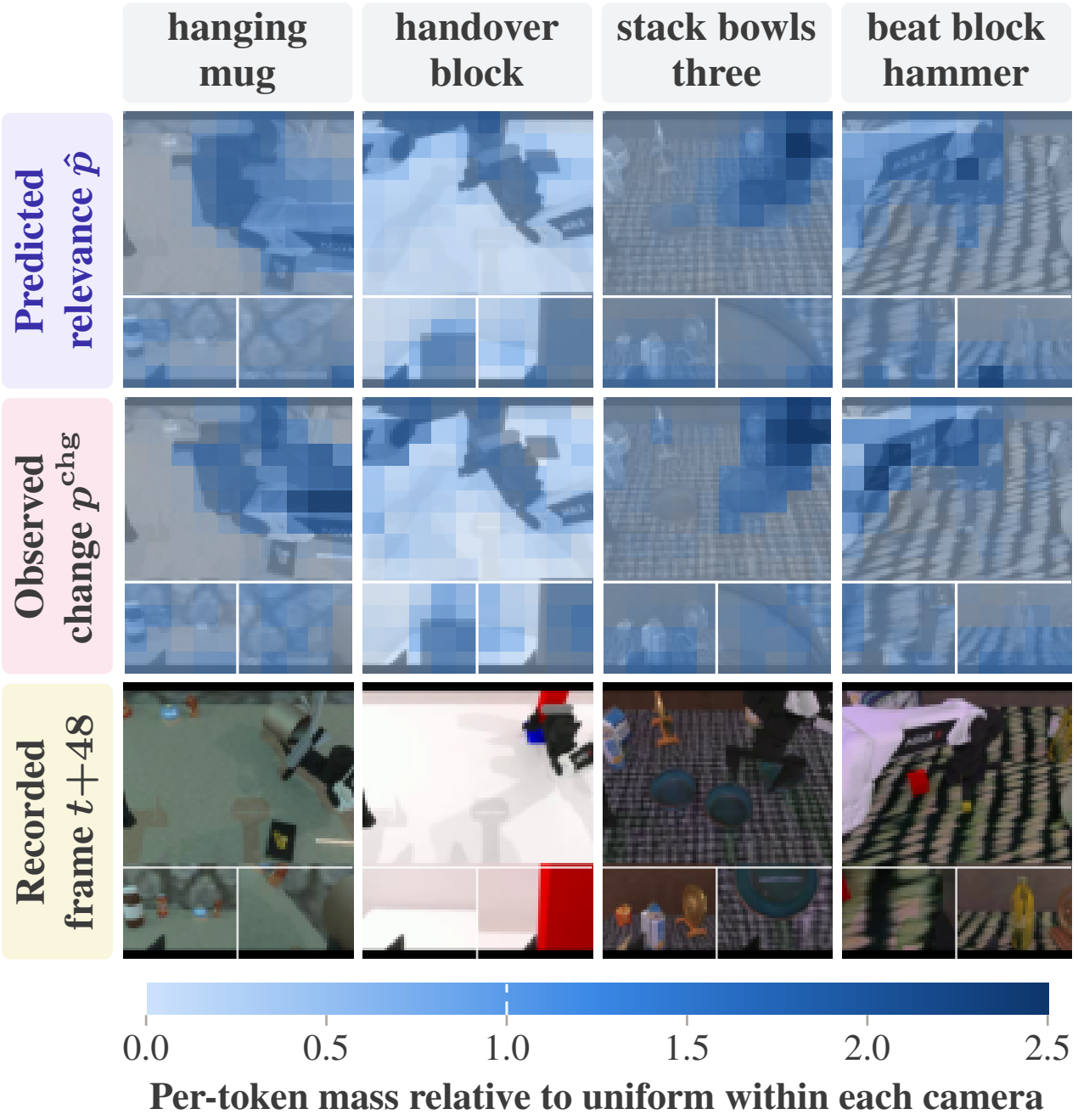}
\vspace{-5mm}
\caption{\emph{Predicted relevance and observed change.}
Columns correspond to tasks, with the head view shown above the wrist views in each panel. Colors depict per-token mass relative to a uniform baseline within each camera on a shared scale.}
\label{fig:relevance_maps}
\end{figure}

\begin{figure*}[!tp]
\centering
\begin{minipage}{0.975\textwidth}
\input{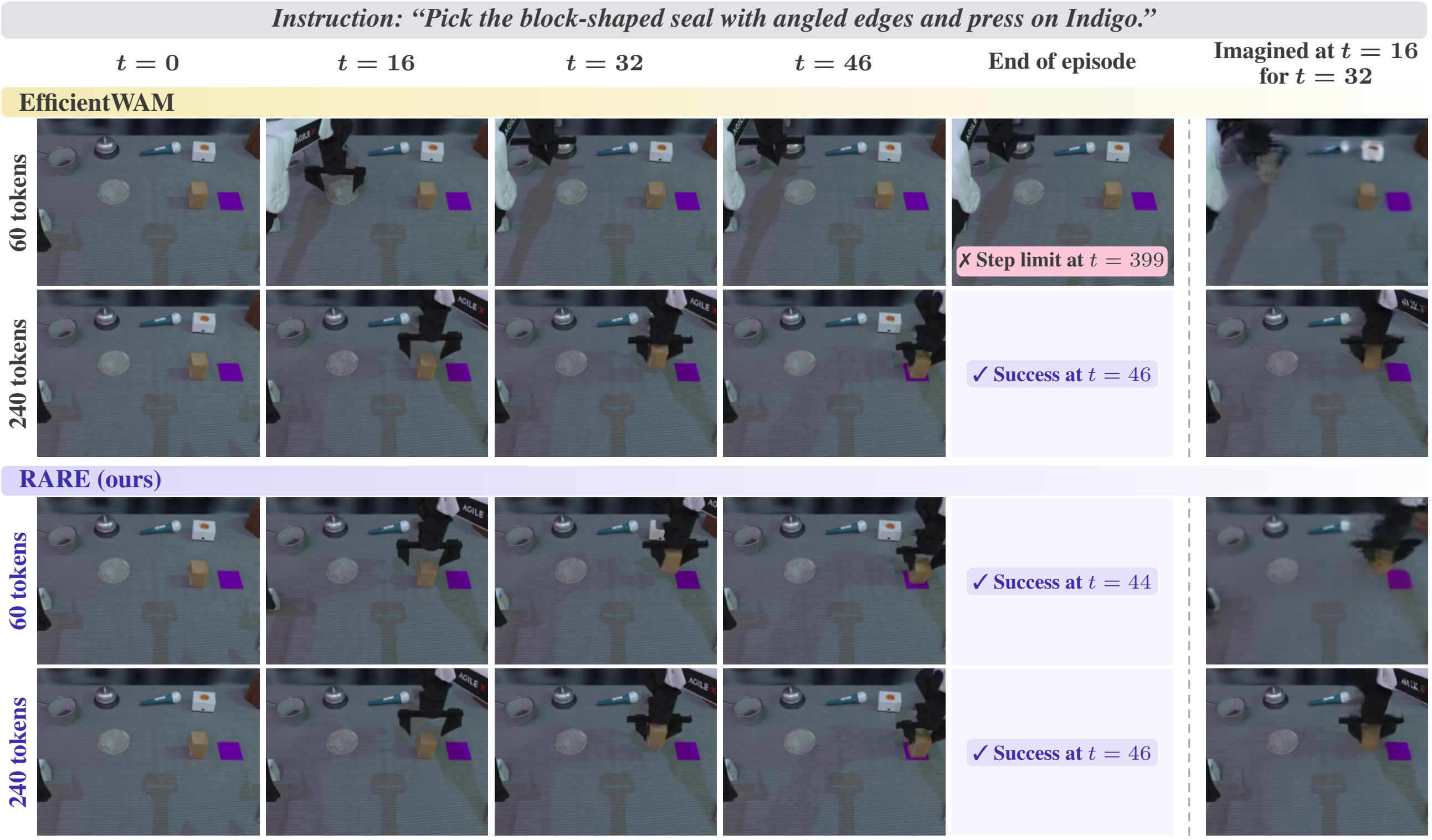}
\vspace{-6mm}
\caption{\emph{A randomized \texttt{stamp\_seal} rollout.}
Columns: robot steps $t$, outcome and imagined future. Rows ending before $t=46$ show their final frame there. At 60 future tokens, only \ourmethod succeeds.}
\label{fig:rollout_stamp_seal}
\end{minipage}
\vspace{-3mm}
\end{figure*}

\noindent\textbf{Relevance during training.}
\Cref{fig:training_dynamics} plots the relevance divergence, feature displacement, and steering weights throughout training.
Sites 1--4 follow the encoder stages, and site 5 precedes middle self-attention.
Panel (a) shows five-point running medians, while the dotted lines in panel (c) mark the steering-weight bounds $w_{\min}$ and $w_{\max}$.
Because one training batch is logged every 1,000 updates, consecutive points reflect both batch variation and learning progress.
The KL divergence to the observed-change target $p^{\mathrm{chg}}$ is recorded at every logged point, whereas the divergence to the action-sensitivity target $p^{\mathrm{act}}$ is recorded only when $p^{\mathrm{act}}$ is computed.
At site $\ell$, the relative feature displacement is
$\left(\frac{\sum_a\|x'_{\ell a}-x_{\ell a}\|_2^2}{\sum_a\|x_{\ell a}\|_2^2}\right)^{1/2}.$
Here, $x_{\ell a}$ and $x'_{\ell a}$ denote the features at position $a$ before and after steering, and the sums span all positions of the logged tensor with a positive floor in the denominator.
Reported values average this ratio across sites and logged points.
The divergence to the observed-change target decreases from $4.3\times10^{-2}$ during the steering-only stage to $3.1\times10^{-2}$ in the second half of training.
Similarly, the divergence to the action-sensitivity target, computed on every fourth micro-batch, drops from $3.1\times10^{-1}$ at the first update to an average of $1.6\times10^{-1}$ over the final 20,000 updates.
Steering opens gradually: averaged across the five sites, the relative feature displacement grows from 1.2\% in the steering-only stage to 6.7\% by the end of training.
At that point, four sites exhibit relative displacements of 7\% to 11\%.
At the most active site, the gate approaches its bound $\kappa$, and the steering weights span nearly the full range $[w_{\min},w_{\max}]$.
Specifically, this site's weights reach $w_{\max}$ within the first 1,000 updates and touch a bound on 44 of the 81 logged points, whereas each of the other sites does so on at most two.
In contrast, the fifth site (preceding middle self-attention) maintains a near-zero gate throughout training and yields negligible displacement, yet its attention still contributes to relevance prediction as one of the three modules in the relevance set $\mathcal M$.

\noindent\textbf{Predicted relevance.}
\Cref{fig:relevance_maps} visualizes \ourmethod across four valid temporal windows from the training corpus. The relevance prediction $\hat p$ uses only the current frame and instruction, whereas the observed-change target $p^{\mathrm{chg}}$ and recorded frame at $t+48$ serve as references.
Like the observed-change target, $\hat p$ concentrates around the arm and its motion region, while most of the static background remains below uniform relevance.
However, $\hat p$ is broader than the target and misses several peak-response cells, \eg, on the right side of the \texttt{hanging\_mug} head view.
As in \cref{fig:relevance_main}, \cref{fig:relevance_maps} depicts $\hat p$ rather than the applied feature rotation, which also depends on the steering weights $w_{\ell a}$ and gates $\psi_\ell$.

\noindent\textbf{Scope of the diagnostics.}
These records come from sampled training batches, not from a held-out evaluation of features or relevance.
They show that four sites modify features, but they do not measure how well $\hat p$ agrees with its targets in aggregate, and they include no runs with mismatched instructions.
They therefore support no quantitative claim about relevance accuracy, instruction dependence or the contribution of the learned steering weights to success.
For instruction dependence, \cref{sec:suppl_controls} gives a direct test with an intervention on the trained policy.
Two limits remain: the fifth site's role in the shared relevance prediction has not been isolated by removal, and the visual agreement in \cref{fig:relevance_maps} does not validate $\hat p$ as a saliency map~\cite{adebayo2018sanity}.

\begin{table*}[!tp]
\centering
\footnotesize
\setlength{\tabcolsep}{3pt}
\caption{\emph{Per-task success at 60 future tokens} (out of 100).
Released/Fine-tuned: unsteered EfficientWAM before/after fine-tuning. wL: \ourmethod with relevance-weighted future loss. wL$_{-\mathrm{s}}$/wL$_{-\mathrm{p}}$: wL without relevance supervision/visual prompts. In task rows, italics mark second-best results, including ties. In the Mean row, bold and italics with shading mark the best and second-best.}
\vspace{-3mm}
\label{tab:per_task}
\renewcommand{\arraystretch}{.95}
\begin{tabular}{l cccccc c cccccc}
\toprule
 & \multicolumn{6}{c}{\textcolor{perfseg}{\textbf{Clean}}} & & \multicolumn{6}{c}{\textcolor{perfseg}{\textbf{Randomized}}} \\
\cmidrule(lr){2-7}\cmidrule(l){9-14}
\textbf{Task} & Released & Fine-tuned & wL & wL$_{-\mathrm{s}}$ & wL$_{-\mathrm{p}}$ & \textbf{\ourcell} & & Released & Fine-tuned & wL & wL$_{-\mathrm{s}}$ & wL$_{-\mathrm{p}}$ & \textbf{\ourcell} \\
\midrule
        \texttt{adjust\_bottle} & 99 & 99 & 99 & 99 & \perfsecondcell{97} & 99 &  & 89 & 90 & 90 & 88 & \perfsecondcell{92} & 94 \\
        \texttt{beat\_block\_hammer} & 79 & 85 & 82 & \perfsecondcell{83} & 79 & 85 &  & \perfsecondcell{74} & 77 & 67 & 77 & 71 & 77 \\
        \texttt{blocks\_ranking\_rgb} & 87 & 81 & 84 & 77 & 87 & \perfsecondcell{85} &  & \perfsecondcell{76} & 77 & 74 & 74 & 77 & 72 \\
        \texttt{blocks\_ranking\_size} & 41 & 49 & 43 & 40 & \perfsecondcell{45} & 43 &  & 33 & 35 & 45 & 37 & 42 & \perfsecondcell{43} \\
        \texttt{click\_alarmclock} & 100 & 100 & 100 & 100 & 100 & 100 &  & 98 & 98 & 98 & 98 & 98 & 98 \\
        \texttt{click\_bell} & 100 & 100 & 100 & 100 & 100 & 100 &  & 100 & 100 & 100 & 100 & 100 & 100 \\
        \texttt{dump\_bin\_bigbin} & 89 & 92 & 89 & 84 & 87 & \perfsecondcell{91} &  & \perfsecondcell{87} & 83 & 83 & 89 & \perfsecondcell{87} & 84 \\
        \texttt{grab\_roller} & 100 & 100 & 100 & 100 & 100 & 100 &  & 100 & 100 & 100 & 100 & 100 & 100 \\
        \texttt{handover\_block} & 75 & 71 & 73 & 75 & \perfsecondcell{76} & 79 &  & 59 & 58 & 70 & 63 & 68 & \perfsecondcell{69} \\
        \texttt{handover\_mic} & 79 & 84 & 86 & 82 & \perfsecondcell{87} & 88 &  & 66 & 65 & 75 & 66 & \perfsecondcell{68} & 67 \\
        \texttt{hanging\_mug} & 20 & \perfsecondcell{23} & 21 & 20 & 26 & 22 &  & 17 & 24 & \perfsecondcell{22} & 18 & 14 & \perfsecondcell{22} \\
        \texttt{lift\_pot} & 95 & 95 & \perfsecondcell{96} & 95 & 97 & 95 &  & 89 & 87 & \perfsecondcell{91} & 90 & 92 & \perfsecondcell{91} \\
        \texttt{move\_can\_pot} & 85 & 83 & 83 & \perfsecondcell{84} & 81 & \perfsecondcell{84} &  & 85 & \perfsecondcell{83} & 85 & \perfsecondcell{83} & 81 & \perfsecondcell{83} \\
        \texttt{move\_pillbottle\_pad} & 84 & 84 & 85 & 85 & \perfsecondcell{86} & 87 &  & 78 & 78 & \perfsecondcell{79} & 76 & 72 & 84 \\
        \texttt{move\_playingcard\_away} & 93 & \perfsecondcell{98} & 99 & 94 & \perfsecondcell{98} & 96 &  & 84 & 86 & 85 & \perfsecondcell{90} & 91 & 78 \\
        \texttt{move\_stapler\_pad} & 77 & 83 & \perfsecondcell{81} & 83 & 77 & 77 &  & 66 & 73 & \perfsecondcell{74} & 72 & 71 & 75 \\
        \texttt{open\_laptop} & 90 & 92 & 94 & \perfsecondcell{93} & 90 & 92 &  & 95 & 97 & 97 & \perfsecondcell{96} & 95 & \perfsecondcell{96} \\
        \texttt{open\_microwave} & 94 & 98 & 96 & \perfsecondcell{97} & 95 & \perfsecondcell{97} &  & 87 & 85 & \perfsecondcell{91} & 92 & 87 & \perfsecondcell{91} \\
        \texttt{pick\_diverse\_bottles} & 71 & 72 & 75 & 72 & 78 & \perfsecondcell{77} &  & 65 & \perfsecondcell{71} & 73 & \perfsecondcell{71} & 70 & 73 \\
        \texttt{pick\_dual\_bottles} & 78 & \perfsecondcell{82} & 81 & \perfsecondcell{82} & \perfsecondcell{82} & 83 &  & \perfsecondcell{82} & \perfsecondcell{82} & 83 & \perfsecondcell{82} & \perfsecondcell{82} & \perfsecondcell{82} \\
        \texttt{place\_a2b\_left} & \perfsecondcell{89} & 87 & \perfsecondcell{89} & 88 & 88 & 91 &  & \perfsecondcell{87} & 86 & 88 & 86 & 86 & \perfsecondcell{87} \\
        \texttt{place\_a2b\_right} & \perfsecondcell{89} & \perfsecondcell{89} & 90 & 90 & 88 & 88 &  & 85 & 85 & 86 & 90 & 85 & \perfsecondcell{87} \\
        \texttt{place\_bread\_basket} & 82 & 82 & \perfsecondcell{84} & \perfsecondcell{84} & 86 & \perfsecondcell{84} &  & 77 & 76 & 80 & 80 & \perfsecondcell{84} & 85 \\
        \texttt{place\_bread\_skillet} & 90 & \perfsecondcell{91} & 85 & 86 & 93 & 93 &  & \perfsecondcell{82} & 77 & \perfsecondcell{82} & 81 & 81 & 84 \\
        \texttt{place\_burger\_fries} & 98 & 96 & 96 & \perfsecondcell{97} & 98 & 98 &  & \perfsecondcell{97} & 96 & 98 & 95 & 92 & 98 \\
        \texttt{place\_can\_basket} & 77 & 82 & 83 & \perfsecondcell{87} & 91 & 83 &  & 82 & 85 & \perfsecondcell{87} & 84 & 90 & 83 \\
        \texttt{place\_cans\_plasticbox} & 99 & 99 & 99 & \perfsecondcell{98} & \perfsecondcell{98} & 99 &  & \perfsecondcell{97} & \perfsecondcell{97} & \perfsecondcell{97} & 96 & \perfsecondcell{97} & 99 \\
        \texttt{place\_container\_plate} & 96 & \perfsecondcell{98} & 97 & 95 & 99 & \perfsecondcell{98} &  & \perfsecondcell{99} & 98 & 100 & \perfsecondcell{99} & 100 & 98 \\
        \texttt{place\_dual\_shoes} & \perfsecondcell{77} & 72 & \perfsecondcell{77} & 75 & 82 & 75 &  & 83 & 84 & \perfsecondcell{86} & 88 & \perfsecondcell{86} & 85 \\
        \texttt{place\_empty\_cup} & 81 & 84 & 93 & 88 & 89 & \perfsecondcell{91} &  & 69 & 69 & \perfsecondcell{75} & 76 & 68 & 76 \\
        \texttt{place\_fan} & 87 & 85 & 89 & \perfsecondcell{91} & 92 & 89 &  & 85 & \perfsecondcell{92} & 91 & 87 & 91 & 93 \\
        \texttt{place\_mouse\_pad} & \perfsecondcell{91} & 89 & 92 & 89 & \perfsecondcell{91} & \perfsecondcell{91} &  & 78 & \perfsecondcell{80} & 78 & \perfsecondcell{80} & 78 & 81 \\
        \texttt{place\_object\_basket} & \perfsecondcell{85} & 82 & 84 & 84 & \perfsecondcell{85} & 86 &  & \perfsecondcell{88} & 86 & 83 & 91 & 85 & \perfsecondcell{88} \\
        \texttt{place\_object\_scale} & 90 & \perfsecondcell{94} & 90 & 91 & 97 & \perfsecondcell{94} &  & 85 & \perfsecondcell{88} & 87 & \perfsecondcell{88} & 89 & 87 \\
        \texttt{place\_object\_stand} & \perfsecondcell{95} & 94 & 93 & 96 & 96 & 96 &  & 90 & 87 & \perfsecondcell{91} & 92 & 90 & 89 \\
        \texttt{place\_phone\_stand} & 74 & 78 & 76 & \perfsecondcell{77} & 75 & 73 &  & 64 & 70 & \perfsecondcell{68} & 67 & \perfsecondcell{68} & 70 \\
        \texttt{place\_shoe} & 90 & \perfsecondcell{89} & 90 & \perfsecondcell{89} & 90 & 90 &  & 90 & \perfsecondcell{92} & 94 & 91 & 89 & 90 \\
        \texttt{press\_stapler} & 99 & \perfsecondcell{97} & \perfsecondcell{97} & \perfsecondcell{97} & 96 & 96 &  & 99 & 97 & \perfsecondcell{98} & \perfsecondcell{98} & 96 & 97 \\
        \texttt{put\_bottles\_dustbin} & 26 & \perfsecondcell{32} & \perfsecondcell{32} & 31 & \perfsecondcell{32} & 36 &  & 40 & \perfsecondcell{46} & \perfsecondcell{46} & 45 & 44 & 48 \\
        \texttt{put\_object\_cabinet} & 56 & 66 & \perfsecondcell{64} & 62 & 59 & 63 &  & \perfsecondcell{57} & 54 & 50 & 59 & 56 & \perfsecondcell{57} \\
        \texttt{rotate\_qrcode} & \perfsecondcell{75} & 74 & 72 & 76 & 72 & 73 &  & 66 & 60 & \perfsecondcell{73} & 72 & \perfsecondcell{73} & 79 \\
        \texttt{scan\_object} & 75 & 70 & 70 & 67 & \perfsecondcell{72} & 67 &  & 61 & 68 & 64 & 65 & 63 & \perfsecondcell{67} \\
        \texttt{shake\_bottle} & 100 & \perfsecondcell{99} & \perfsecondcell{99} & 100 & 98 & \perfsecondcell{99} &  & 96 & 98 & 96 & 96 & 96 & \perfsecondcell{97} \\
        \texttt{shake\_bottle\_horizontally} & 100 & 100 & \perfsecondcell{99} & 100 & \perfsecondcell{99} & 100 &  & \perfsecondcell{97} & 98 & 98 & 98 & \perfsecondcell{97} & 98 \\
        \texttt{stack\_blocks\_three} & 68 & 74 & \perfsecondcell{77} & 79 & \perfsecondcell{77} & 75 &  & 58 & 62 & \perfsecondcell{63} & 64 & \perfsecondcell{63} & 61 \\
        \texttt{stack\_blocks\_two} & 95 & 92 & 92 & \perfsecondcell{93} & 95 & \perfsecondcell{93} &  & 89 & 91 & 91 & \perfsecondcell{90} & \perfsecondcell{90} & 91 \\
        \texttt{stack\_bowls\_three} & \perfsecondcell{58} & 56 & 63 & 54 & \perfsecondcell{58} & \perfsecondcell{58} &  & 50 & 51 & 59 & 54 & \perfsecondcell{56} & \perfsecondcell{56} \\
        \texttt{stack\_bowls\_two} & 83 & 86 & \perfsecondcell{88} & 87 & 84 & 89 &  & 86 & \perfsecondcell{93} & 91 & 92 & 94 & \perfsecondcell{93} \\
        \texttt{stamp\_seal} & \perfsecondcell{84} & 83 & 85 & 82 & 85 & 80 &  & 63 & 66 & 69 & 65 & 69 & \perfsecondcell{67} \\
        \texttt{turn\_switch} & 44 & 46 & 46 & \perfsecondcell{45} & \perfsecondcell{45} & 46 &  & \perfsecondcell{58} & 57 & 56 & \perfsecondcell{58} & 60 & 57 \\
\midrule
        \rowcolor{perffinetuned} \textbf{Mean} & 81.8 & 82.7 & 83.2 & 82.5 & \cellcolor{perfbest}\perfbestcell{83.6} & \cellcolor{perfsecond}\perfsecondcell{83.5} &  & 77.8 & 78.8 & \cellcolor{perfsecond}\perfsecondcell{80.1} & 79.8 & 79.5 & \cellcolor{perfbest}\perfbestcell{80.5} \\
\bottomrule
\end{tabular}
\end{table*}

\section{Qualitative rollouts}
\label{sec:suppl_rollouts}
\Crefrange{fig:rollout_stamp_seal}{fig:rollout_put_bottles_dustbin} compare five selected randomized scenes across models and future-token budgets.
Candidate scenes were chosen from the outcomes of EfficientWAM in the complete evaluation.
For each of the eight tasks other than \texttt{place\_empty\_cup} with the largest success gap between EfficientWAM with 240 and 60 tokens, we selected the first evaluation episode in which it fails with 60 tokens and succeeds with 240, with this contrast preserved when re-run using one fixed instruction.
We show five candidates in which \ourmethod matches or exceeds the corresponding baseline's success outcome at both token budgets.
\ourmethod succeeds with both budgets in the first two displayed scenes and with 240 tokens only in the other three.
Each rollout is re-run with one fixed instruction, so its outcome can differ from the same episode in the complete evaluation.
\Cref{fig:qualitative} was selected from a separate, earlier evaluation of 12 episodes. On the same episode in the complete evaluation, the outcomes were reversed: EfficientWAM with 60 tokens succeeded and \ourmethod with 60 tokens failed.

\noindent\textbf{Rollout outcomes.}
In \texttt{stamp\_seal} (\cref{fig:rollout_stamp_seal}), EfficientWAM with 60 tokens reaches the step limit, whereas \ourmethod completes the task at $t=44$, close to both 240-token models ($t=46$).
In \texttt{blocks\_ranking\_size} (\cref{fig:rollout_blocks_ranking_size}), \ourmethod with 60 tokens also succeeds, but only at $t=707$, much later than both 240-token models ($t=195$), and EfficientWAM with 60 tokens reaches the step limit.
In \texttt{scan\_object}, \texttt{handover\_mic} and \texttt{put\_bottles\_dustbin} (\crefrange{fig:rollout_scan_object}{fig:rollout_put_bottles_dustbin}), both models fail with 60 tokens and succeed with 240 tokens at nearly the same step.
These three scenes therefore show the limits of the 60-token budget rather than a steering gain.

\begin{figure*}[!tp]
\centering
\input{figures/qualitative_blocks_ranking_size_4300004}
\vspace{-6mm}
\caption{\emph{A randomized \texttt{blocks\_ranking\_size} rollout.}
Columns: robot steps $t$, outcome and imagined future. At 60 future tokens, \ourmethod finishes at $t=707$, after the last shown step.}
\label{fig:rollout_blocks_ranking_size}
\par\vspace{4pt}
\begin{minipage}{0.975\textwidth}
\input{figures/qualitative_scan_object_4300090}
\vspace{-6mm}
\caption{\emph{A randomized \texttt{scan\_object} rollout.}
Columns: robot steps $t$, outcome and imagined future. Early finishes repeat the final frame at later shown steps. Both models fail with 60 and succeed with 240 future tokens.}
\label{fig:rollout_scan_object}
\end{minipage}
\vspace{-1.5mm}
\end{figure*}

\begin{figure*}[!p]
\centering
\begin{minipage}{0.975\textwidth}
\input{figures/qualitative_handover_mic_4300006}
\vspace{-6mm}
\caption{\emph{A randomized \texttt{handover\_mic} rollout.}
Columns: robot steps $t$, outcome and imagined future. Early finishes repeat the final frame at later shown steps. Both models fail with 60 and succeed with 240 future tokens.}
\label{fig:rollout_handover_mic}
\par\vspace{4pt}
\input{figures/qualitative_put_bottles_dustbin_4300006}
\vspace{-6mm}
\caption{\emph{A randomized \texttt{put\_bottles\_dustbin} rollout.}
Columns: robot steps $t$, outcome and imagined future. Early finishes repeat the final frame at later shown steps. Both models fail with 60 and succeed with 240 future tokens.}
\label{fig:rollout_put_bottles_dustbin}
\end{minipage}
\end{figure*}

\end{document}